\pdfoutput=1
\documentclass{article}

\usepackage[preprint]{neurips_2025}

\usepackage[utf8]{inputenc}
\usepackage[T1]{fontenc}
\input{glyphtounicode}
\usepackage{hyperref}
\usepackage{url}
\usepackage{booktabs}
\usepackage{amsfonts}
\usepackage{amsmath}
\usepackage{amssymb}
\usepackage{amsthm}
\usepackage{nicefrac}
\usepackage{microtype}
\usepackage[table]{xcolor}
\usepackage{multirow}
\usepackage{graphicx}
\usepackage{subcaption}
\usepackage{algorithm}
\usepackage{algpseudocode}
\usepackage{pifont}
\usepackage{enumitem}
\usepackage{placeins}

\definecolor{weftred}{HTML}{C82423}
\definecolor{weftgreen}{HTML}{1D8348}
\definecolor{weftblue}{HTML}{1F6FB2}
\definecolor{weftours}{HTML}{FCEEE5}
\definecolor{weftourssoft}{HTML}{FDF6F1}
\definecolor{weftref}{HTML}{F4F6F9}

\newcommand{\wefttop}{\hline\hline}
\newcommand{\weftbot}{\hline\hline}
\newcommand{\cmark}{\textcolor{weftred!85!black}{\ding{51}}}
\newcommand{\cmgray}{\textcolor{black!70}{\ding{51}}}
\newcommand{\xmark}{\textcolor{gray!55}{\textendash}}

\newtheorem{proposition}{Proposition}
\theoremstyle{remark}
\newtheorem{remark}{Remark}[section]

\hypersetup{
    colorlinks=true,
    linkcolor=weftblue,
    citecolor=weftblue,
    urlcolor=weftblue
}

\title{Can Deliberative Thinking\\
Replace Ground-Truth Verifiers?\\[2pt]
Compiling Verification Compute into Weights\\
for Zero-Label Self-Evolution}

\author{%
  Haoyue Liu$^{1}$ \qquad
  Yiming Xu$^{2}$ \qquad
  Tengyu Ma$^{2}$ \qquad
  Xiaoying Tang$^{1}$\thanks{Corresponding author.} \\
  $^{1}$The Chinese University of Hong Kong, Shenzhen \qquad
  $^{2}$Dalian University of Technology
}

\begin{document}

\maketitle

\begin{abstract}
Reinforcement learning with verifiable rewards (RLVR) improves reasoning in large language models, yielding strong gains on mathematics and code. However, it relies on gold answers or unit-test sandboxes; when recent label-free methods replace them with fast-mode majority voting or token confidence, they reinforce wrong pluralities and shrink \texttt{Pass@N} by 1.3 to 2.7 points on \texttt{Qwen3-4B} and \texttt{Qwen3-8B}. Yet we find reliable verification is not missing from the policy: under deliberative thinking, the same weights verify and repair candidate derivations 9.6 to 11.1 points more accurately than majority voting across \texttt{Qwen3-4B} and \texttt{Qwen3-8B} (89.1\%--89.3\% overall), and even solve up to 22.6\% of prompts where all fast rollouts fail. We therefore introduce Compute-to-Weights (\textsc{C2W}), an online self-evolution framework with (1) a unanimity-gated blind deliberative self-audit that skips mastered unanimous prompts while stripping vote counts and shuffling distinct candidates on ambiguous prompts, and (2) same-weight Self-LUFFY consolidation that rescues low-support prompts under bounded policy shaping alongside KL-free DAPO. Extensive numerical results across eight math, code, and PhD science (\texttt{GPQA-Diamond}) benchmarks demonstrate that \textsc{C2W} outperforms all label-free RLIF and self-distillation baselines on \texttt{Qwen3-4B} and \texttt{Qwen3-8B}, adding 3.3 to 5.8 points on competition math while expanding \texttt{Pass@N} by 5.8 to 7.3 points. It even surpasses supervised Oracle \texttt{GRPO-GT} by 2.2 points on both scales and ranks first overall on 8B \texttt{GPQA-Diamond} (50.51\%), while generalizing to concise 16k Thinking Mode (69.09\% math and +5.07 OOD code at $-12.7\%$ tokens) and zero-unit-test coding.
\end{abstract}

\begin{figure}[h!]
\centering
\vspace{-4pt}
{\phantomsubcaption\label{fig:teaser_paradigm}}{\phantomsubcaption\label{fig:teaser_bars}}
\includegraphics[width=0.96\textwidth]{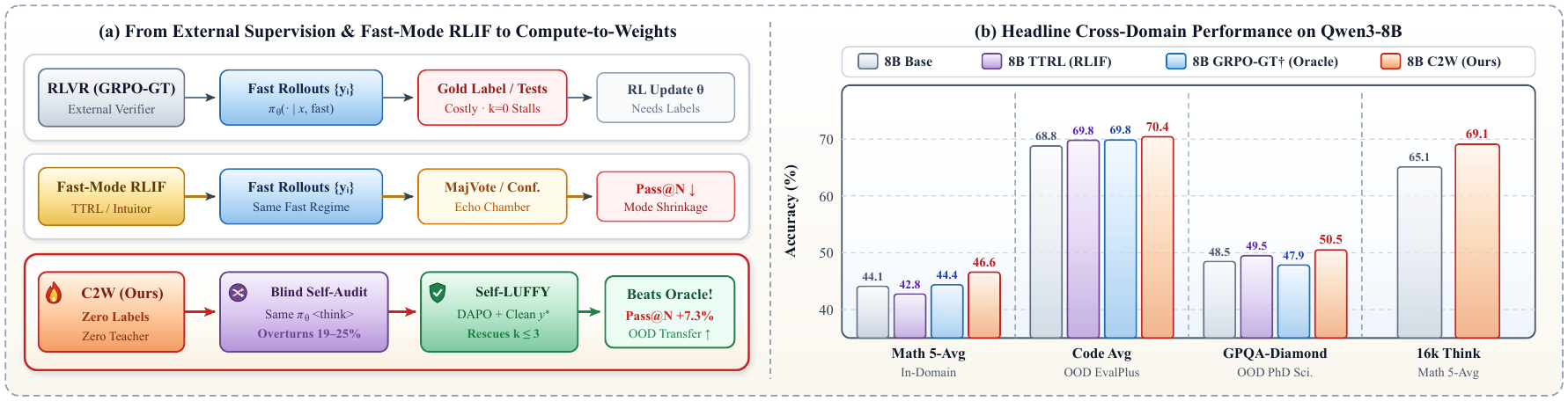}
\vspace{-1pt}
\caption{\textbf{Overview of Compute-to-Weights (\textsc{C2W}) and cross-domain results on \texttt{Qwen3-8B}.} \textbf{(a)} Supervised RLVR needs gold labels or tests, while fast-mode RLIF (\textsc{TTRL}, \textsc{Intuitor}) reinforces wrong pluralities and shrinks \texttt{Pass@N}; \textsc{C2W} compiles deliberative self-auditing and Same-Weight Self-LUFFY into fast weights with zero labels or teachers. \textbf{(b)} Zero-label \textsc{C2W} leads fast-mode RLIF and Oracle \texttt{GRPO-GT} across math, OOD code, \texttt{GPQA-Diamond}, and 16k Thinking Mode.}
\label{fig:teaser}
\vspace{-8pt}
\end{figure}

\section{Introduction}
\label{sec:intro}

Reinforcement learning with verifiable rewards (RLVR)~\citep{shao2024deepseekmath,guo2025deepseekr1,yu2025dapo} has driven recent advances in mathematical and programmatic reasoning, yet every training query still requires a gold answer, an executable test suite, or an external teacher. Existing attempts to remove external verifiers pay a steep price on capable backbones. Fast-mode Reinforcement Learning from Internal Feedback (RLIF)—majority-voting \textsc{TTRL}~\citep{zuo2025ttrl}, self-certainty \textsc{Intuitor}~\citep{zhao2026intuitor}, and entropy-minimizing \textsc{RENT}~\citep{prabhudesai2025rent}—scores rollouts in the same fast regime being trained, reinforcing wrong pluralities and lowering \texttt{Pass@N} by 1.29 to 2.68 points (Figure~\ref{fig:hero_frontier}). Self-distillation~\citep{zhao2026opsd,ichihara2026op2sd} and offline self-thinking SFT match token distributions without checking correctness, losing 1.57 to 8.01 points on competition math. But is an external verifier needed at all, or does the policy already know how to catch its own errors and merely leave that ability unused during fast generation?

To a large extent, it already knows. Probing frozen \texttt{Qwen3-4B} and \texttt{Qwen3-8B} rollouts on 300 held-out math prompts (Figure~\ref{fig:audit_probe}), pseudo-label accuracy rises from 78.0\%--79.7\% under majority voting to 89.1\%--89.3\% when the same weights audit candidates in deliberative thinking mode, solving up to 22.6\% of prompts where all eight fast rollouts fail. Naive self-training loses this signal for two reasons: fast non-thinking judging commits 20--24 harmful flips and revealing vote counts induces popularity sycophancy~\citep{sharma2024sycophancy}, while zero-support prompts ($k{=}0$) give zero on-policy RL gradient and unweighted offline SFT collapses under exposure bias. So the verification signal is already inside the weights, which raises a question: \emph{can we compile that deliberative check permanently into fast weights, with no labels, no external teacher, and no unit tests?}

To address this question, we introduce Compute-to-Weights (\textsc{C2W}), an online post-training procedure that reads verification where it already exists and writes it back into the policy (Figure~\ref{fig:teaser}). Given an unlabeled prompt, \textsc{C2W} draws eight fast rollouts and skips the 44\%--48\% of prompts where all eight agree (already 96.9\%--97.5\% accurate). On the rest, it strips vote counts from up to three shortest cluster representatives, shuffles their order, and asks the same weights in thinking mode to audit every step or solve from scratch. All eight rollouts are scored against the audited answer; when three or fewer pass, \textsc{C2W} replaces the longest failed rollout with the auditor's clean post-\texttt{</think>} derivation under bounded policy shaping~\citep{yan2025luffy} alongside KL-free DAPO~\citep{yu2025dapo}.

Our contributions are summarized as follows:
\begin{itemize}[leftmargin=1.35em, itemsep=1pt, topsep=1.5pt, parsep=0pt]
    \item \textbf{Discovery: verification survives inside the weights.} Probing \texttt{Qwen3-4B} and \texttt{Qwen3-8B} on held-out rollouts, we find deliberative thinking verifies candidate derivations 9.6 to 11.1 points more accurately than majority voting (up to 89.3\%) and solves up to 22.6\% of $k{=}0$ failures using the same weights.
    \item \textbf{Mechanism: what blocks naive self-evolution.} Pinning down each loss of signal, we show non-thinking self-judging costs 2.3 to 3.9 points via 20--24 harmful flips, exposing vote counts cuts majority-wrong recoveries by 29\%, and token-level KL or offline SFT loses 3.4 to 8.0 points.
    \item \textbf{Method: zero-label compilation into weights.} Turning both findings into \textsc{C2W} with zero labels, teachers, or tests wins 8 of 9 math+code columns on \texttt{Qwen3-4B/8B}, beats Oracle \texttt{GRPO-GT} by 2.2 points while expanding \texttt{Pass@N} by 5.8--7.3 points, ranks first overall on 8B \texttt{GPQA-Diamond} (50.51\%), and generalizes to concise 16k Thinking (69.09\%, $-12.7\%$ tokens) and zero-test coding.
\end{itemize}

\section{Method}
\label{sec:method}

\begin{figure}[t]
\centering
\includegraphics[width=0.93\textwidth]{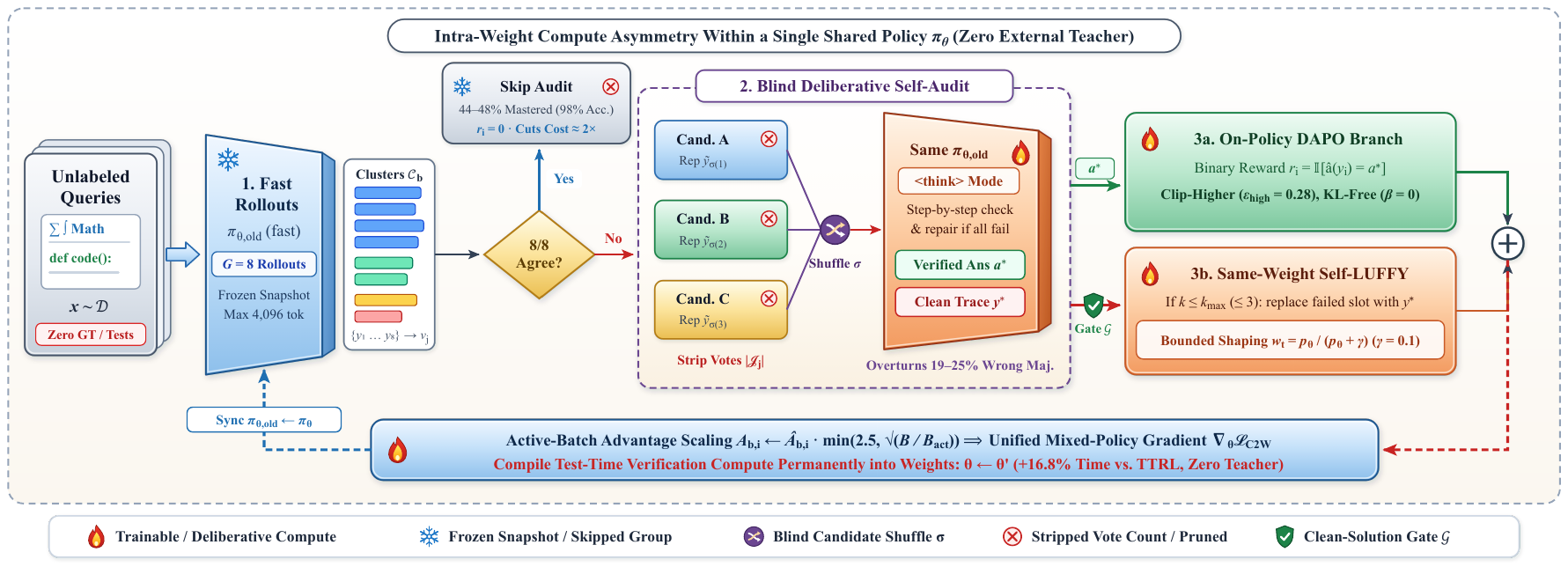}
\vspace{-1pt}
\caption{\textbf{Overview of an online \textsc{C2W} step.} Given an unlabeled prompt $x$, synchronized $\pi_{\theta_{\text{old}}}$ draws $G{=}8$ fast rollouts and skips $8/8$-unanimous prompts ($44$--$48\%$ of batches). On ambiguous prompts, \textsc{C2W} strips vote counts, shuffles up to three shortest cluster representatives, and queries the same weights in thinking mode for a blind deliberative audit ($a^\star, y^\star$), combining KL-free DAPO with gated Same-Weight Self-LUFFY rescue when $k \le k_{\max}$.}
\label{fig:framework}
\vspace{-4pt}
\end{figure}

\textsc{C2W} (Figure~\ref{fig:framework}) compiles deliberative verification into fast weights before fast-mode consensus locks in errors. We pin down where fast-mode RLIF fails (Section~\ref{sec:prelim}), audit ambiguous prompts without popularity cues (Section~\ref{sec:audit}), consolidate clean derivations on low-support prompts (Section~\ref{sec:consolidation}), and verify the resulting reward signal across scales (Section~\ref{sec:direct_verif}).

\subsection{Preliminaries and motivation}
\label{sec:prelim}

Consider an unlabeled prompt corpus $\mathcal{D}$ (mathematical problems or code specifications) and a single hybrid-reasoning policy $\pi_\theta$ supporting fast generation $\pi_\theta(\cdot \mid x, \text{fast})$ and deliberative thinking $\pi_\theta(\cdot \mid \cdot, \text{think})$ with shared weights $\theta$~\citep{yang2025qwen3}. At each online step, we synchronize a rollout snapshot $\pi_{\theta_{\text{old}}} \leftarrow \pi_\theta$ and draw $G{=}8$ fast rollouts $\{y_1, \dots, y_G\} \sim \pi_{\theta_{\text{old}}}(\cdot \mid x, \text{fast})$ with parsed answers $\{\hat{a}_1, \dots, \hat{a}_G\}$. Grouping parseable answers by symbolic equivalence yields $M$ clusters $\mathcal{C} = \{(v_j, \mathcal{I}_j)\}_{j=1}^M$ ordered by descending size $|\mathcal{I}_1| \ge \dots \ge |\mathcal{I}_M|$, breaking ties by shortest rollout length.

Relative to the unobserved true answer $a_{\text{gold}}$, two mechanisms stall fast-mode RLIF at this stage: (1) \emph{Plurality lock-in.} On hard multi-step problems, shared algebraic slips often form the largest cluster ($v_1 \neq a_{\text{gold}}$). Rewarding $v_1$ or fast token confidence actively penalizes valid minority derivations and collapses \texttt{Pass@N}. (2) \emph{Zero-support gradient starvation.} When $k_{\text{gold}} = \sum_{i=1}^G \mathbb{I}[\hat{a}_i = a_{\text{gold}}] = 0$, every fast rollout is wrong; even an oracle outcome checker assigns uniform zero reward and produces zero policy gradient. Blind deliberative auditing with trace rescue resolves both (Proposition~\ref{prop:lockin}; proof in Appendix~\ref{app:proof}).

\begin{proposition}[Plurality lock-in vs.\ deliberative audit and rescue]
\label{prop:lockin}
Let $G$ i.i.d.\ fast rollouts place probability $q \in (0, \tfrac{1}{2})$ on $a_{\text{gold}}$ and $p_w > q$ on a dominant wrong answer $a_w$. Under group-centered outcome rewards $\hat{A}_i = (r_i - \bar{r})/\sigma_r$: (i) majority-vote rewards $r_i^{\text{maj}} = \mathbb{I}[\hat{a}_i = v_1]$ satisfy $\lim_{G\to\infty}\mathbb{P}(v_1 = a_w) = 1$, assigning negative asymptotic advantage to correct rollouts, while on-policy outcome RL yields zero gradient with probability $(1-q)^G$; (ii) a blind auditor returning $a^\star = a_{\text{gold}}$ with accuracy $\alpha > \tfrac{1}{2}$ ensures strictly positive expected reward gap $\mathbb{E}[r_i \mid \hat{a}_i{=}a_{\text{gold}}] - \mathbb{E}[r_i \mid \hat{a}_i{\neq}a_{\text{gold}}] \ge 2\alpha - 1 > 0$, and replacing one failed slot with a verified trace $y^\star$ on $k{=}0$ guarantees non-degenerate variance $\mathrm{Var}(r) = \frac{G-1}{G^2} > 0$.
\end{proposition}

\subsection{Unanimity-gated blind deliberative self-audit}
\label{sec:audit}

The diagnosis suggests the remedy: skip prompts the fast policy has already mastered, and audit the remaining prompts in thinking mode without revealing which candidate won the fast vote.

\paragraph{Unanimity skipping.}
On 44.1\% (4B) to 48.0\% (8B) of training prompts, all $G{=}8$ fast rollouts agree on one valid answer ($M{=}1, |\mathcal{I}_1|{=}G$). Direct evaluation against held-out ground truth (Section~\ref{sec:direct_verif}) shows that these $8/8$-unanimous groups are already 96.9\%--97.5\% accurate and carry zero within-group reward variance. \textsc{C2W} sets $r_{b,\cdot}{=}0$ and skips auditing on every unanimous prompt, cutting deliberative overhead nearly in half.

\paragraph{Blind shuffling and gated reward.}
For each non-unanimous prompt $x_b$, we take the shortest rollout $\tilde{y}_j$ from each of the top $K_b = \min(3, M)$ clusters. To prevent sycophantic conformity to the plurality answer, we discard all vote counts $|\mathcal{I}_j|$ and draw a uniform random permutation $\sigma$ over $\{1,\dots,K_b\}$, formatting $\tilde{\mathcal{R}}_b = (\tilde{y}_{\sigma(1)}, \dots, \tilde{y}_{\sigma(K_b)})$ as anonymized \texttt{Candidate A/B/C} (or a single-candidate adversarial check when $M{=}1$ with $|\mathcal{I}_1|{<}G$; verbatim prompts in Appendix~\ref{app:prompts}). Querying the same snapshot $\pi_{\theta_{\text{old}}}(\cdot \mid x_b, \tilde{\mathcal{R}}_b, \text{think})$ (\texttt{temperature}$=0.6$, max $6{,}144$ tokens) produces an internal thinking audit $z_b^\star$ that checks each candidate step-by-step—deriving the answer independently if all candidates fail—followed by a self-contained post-\texttt{</think>} solution $y_b^\star$ ending in \texttt{\textbackslash boxed\{$a_b^\star$\}}. Letting $\mathcal{V}_b$ denote clean termination with closed \texttt{</think>} and parseable $a_b^\star$, each fast rollout receives a binary reward:
\begin{equation}
    r_{b,i} = \begin{cases}
        \mathbb{I}\big[\text{MathEquiv}(\hat{a}_{b,i},\, a_b^\star)\big], & \text{if } |\mathcal{I}_1| < G \text{ and } \mathcal{V}_b \text{ holds}, \\
        0, & \text{otherwise (unanimous skip or malformed audit)}.
    \end{cases}
    \label{eq:audit_reward}
\end{equation}
For \emph{zero-unit-test code}, $\pi_{\theta_{\text{old}}}$ mentally traces edge cases (empty inputs, boundary sizes, off-by-one indexing) across up to four shuffled code candidates in thinking mode, returning a JSON \texttt{\{"pass":[...],"fail":[...]\}} partition and a clean Python implementation $y_b^\star$ whenever $k_b \le k_{\max}$.

\subsection{Same-weight Self-LUFFY and mixed-policy update}
\label{sec:consolidation}

\begin{algorithm}[t]
\small
\caption{\textbf{Compute-to-Weights (\textsc{C2W})} Online Self-Evolution Step (Zero GT, Zero External Teacher)}
\label{alg:c2w}
\begin{algorithmic}[1]
\Require Unlabeled batch $\{x_b\}_{b=1}^B \sim \mathcal{D}$, shared policy $\pi_\theta$, group size $G{=}8$, rescue cap $k_{\max}{=}3$, shaping $\gamma{=}0.1$.
\State Sync $\pi_{\theta_{\text{old}}} \leftarrow \pi_\theta$; sample $G$ fast rollouts $\{y_{b,i}\}_{i=1}^G \sim \pi_{\theta_{\text{old}}}(\cdot \mid x_b, \text{fast})$ for each $x_b$.
\For{each prompt $x_b$ in batch}
    \State Cluster answers $\mathcal{C}_b$; \textbf{if} $8/8$ unanimous \textbf{then} set $r_{b,\cdot}{=}0$ and \textbf{continue} \Comment{{\scriptsize Skips $44$--$48\%$ mastered}}
    \State Strip vote counts from top $\le 3$ shortest cluster reps and randomly shuffle into $\tilde{\mathcal{R}}_b$.
    \State Sample blind deliberative audit: $(z_b^\star, y_b^\star) \sim \pi_{\theta_{\text{old}}}(\cdot \mid x_b, \tilde{\mathcal{R}}_b, \text{think})$.
    \State \textbf{if} truncated, unclosed \texttt{</think>}, or unparseable $a_b^\star$ \textbf{then} set $r_{b,\cdot}{=}0$ and \textbf{continue}
    \State Score rollouts $r_{b,i} \leftarrow \mathbb{I}[\text{MathEquiv}(\hat{a}_{b,i}, a_b^\star)]$, $m_{b,i} \leftarrow 0$, $k_b \leftarrow \sum_{i=1}^G r_{b,i}$.
    \If{$k_b \le k_{\max}$ \textbf{and} $\mathcal{G}(y_b^\star, a_b^\star)$ passes Clean-Solution Gate}
        \State Replace longest failed slot $i_{\text{rep}}$: $y_{b,i_{\text{rep}}} \leftarrow y_b^\star$, $r_{b,i_{\text{rep}}} \leftarrow 1$, $m_{b,i_{\text{rep}}} \leftarrow 1$.
    \EndIf
\EndFor
\State Compute active-batch scaled advantages $A_{b,i}$ (Eq.~\ref{eq:adv}) and update $\theta$ for $\mu{=}2$ epochs via $\mathcal{L}_{\text{C2W}}$ (Eq.~\ref{eq:c2w_loss}).
\end{algorithmic}
\end{algorithm}

Let $k_b = \sum_{i=1}^G r_{b,i}$ denote the number of verified fast rollouts and $L_{\max}{=}4{,}096$. Whenever $k_b \le k_{\max}$ ($k_{\max}{=}3$) and the post-\texttt{</think>} derivation $y_b^\star$ passes a deterministic \emph{Clean-Solution Gate} $\mathcal{G}(y_b^\star, a_b^\star)$ (at least 250 characters, zero leaked meta-audit phrases such as ``Candidate A/B/C'' or raw \texttt{<think>} tags, token length in $[100, L_{\max}]$, and boxed answer matching $a_b^\star$), we overwrite the \emph{longest} failed rollout $y_{b,i_{\text{rep}}}$ with $y_b^\star$ and mark $r_{b,i_{\text{rep}}}{=}1, m_{b,i_{\text{rep}}}{=}1$ ($m_{b,i}{=}0$ for on-policy slots).

Degenerate groups ($\mathrm{std}(r_b) < 10^{-6}$, including skipped unanimous prompts) receive $A_{b,i}{=}0$; the $B_{\text{act}} \le B$ active groups with $0 < k_b < G$ are rescaled so skipped prompts do not dilute gradient magnitude:
\begin{equation}
    \hat{A}_{b,i} = \frac{r_{b,i} - \bar{r}_b}{\mathrm{std}(r_b) + 10^{-4}}, \qquad
    A_{b,i} = \hat{A}_{b,i} \cdot \min\!\left(2.5,\; \sqrt{\frac{B}{B_{\text{act}}}}\right).
    \label{eq:adv}
\end{equation}
Letting $\rho_{b,i,t}(\theta) = \frac{\pi_\theta(y_{b,i,t} \mid x_b, y_{b,i,<t})}{\pi_{\theta_{\text{old}}}(y_{b,i,t} \mid x_b, y_{b,i,<t})}$, on-policy tokens ($m_{b,i}{=}0$) follow KL-free \textsc{DAPO}~\citep{yu2025dapo} ($\epsilon_{\text{low}}{=}0.20, \epsilon_{\text{high}}{=}0.28, \beta{=}0$), while rescued tokens ($m_{b,i}{=}1$) use stop-gradient regularized shaping $p_{b,i,t} = \mathrm{sg}\big(\pi_\theta(y_{b,i,t} \mid x_b, y_{b,i,<t})\big)$ with $\gamma{=}0.1$~\citep{yan2025luffy}:
\begin{align}
    \ell^{\text{on}}_{b,i,t}(\theta) &= -\min\!\Big(\rho_{b,i,t}(\theta)\, A_{b,i},\; \mathrm{clip}\big(\rho_{b,i,t}(\theta), 1{-}\epsilon_{\text{low}}, 1{+}\epsilon_{\text{high}}\big)\, A_{b,i}\Big), \\
    \ell^{\text{off}}_{b,i,t}(\theta) &= -\frac{p_{b,i,t}}{p_{b,i,t} + \gamma}\, A_{b,i} \log \pi_\theta(y_{b,i,t} \mid x_b, y_{b,i,<t}), \\
    \mathcal{L}_{\text{C2W}}(\theta) &= \frac{1}{\sum_{b=1}^{B}\sum_{i=1}^{G} |y_{b,i}|} \sum_{b=1}^{B}\sum_{i=1}^{G} \sum_{t=1}^{|y_{b,i}|} \Big[(1 - m_{b,i})\,\ell^{\text{on}}_{b,i,t}(\theta) + m_{b,i}\,\ell^{\text{off}}_{b,i,t}(\theta)\Big].
    \label{eq:c2w_loss}
\end{align}

\begin{remark}[Why bounded policy shaping beats token-level KL and offline SFT]
\label{rem:shaping}
Token-level forward or reverse KL forces $\pi_\theta$ to imitate every phrasing choice of audited traces, losing 3.35 to 7.04 points on 4B (Section~\ref{sec:ablation}), whereas unweighted SFT on $y_b^\star$ applies unbounded $1/\pi_\theta$ gradients on rare tokens. Weighting by $p_{b,i,t}/(p_{b,i,t}+\gamma) \in (0,1)$ caps the token multiplier at $1/\gamma$ while preserving mixed-policy advantage signs (Algorithm~\ref{alg:c2w}).
\end{remark}

\subsection{Direct verification across scales}
\label{sec:direct_verif}

Frozen measurements on 300 held-out \texttt{OpenThoughts-30k} prompts across \texttt{Qwen3-4B} and \texttt{Qwen3-8B} confirm the mechanism before any weight update (Figure~\ref{fig:audit_probe}; Table~\ref{tab:diag_probe}): blind deliberative auditing lifts pseudo-label accuracy to 89.26\% and 89.08\% ($+9.59$ and $+11.08$ over majority voting, $+11.90$ and $+15.01$ over non-thinking judging) while cutting harmful flips $6$--$10\times$.

\section{Experiments}
\label{sec:results}

In this section, we carry out experiments across eight reasoning, coding, and science benchmarks to address four questions:
\begin{itemize}[leftmargin=1.35em, itemsep=1pt, topsep=1.5pt, parsep=0pt]
    \item \textbf{Q1:} Can zero-label \textsc{C2W} surpass fast-mode RLIF, self-distillation, and Oracle \texttt{GRPO-GT} without shrinking \texttt{Pass@N}? See Section~\ref{sec:main_results}.
    \item \textbf{Q2:} Does \textsc{C2W} transfer zero-shot to PhD science and generalize to 16k Thinking Mode and zero-test coding? See Section~\ref{sec:generality}.
    \item \textbf{Q3:} Do the gains come from blind deliberative auditing rather than fast judging or popularity cues? See Section~\ref{sec:probe}.
    \item \textbf{Q4:} Which design choices matter, how stable is online training, and what does \textsc{C2W} cost to run? See Section~\ref{sec:ablation}.
\end{itemize}

\subsection{Experiment Setup}
\label{sec:setup}

\begin{itemize}[leftmargin=1.35em, itemsep=1pt, topsep=1.5pt, parsep=0pt]
    \item \textbf{Models and corpora.} Eight-baseline post-training and held-out verification probing on \texttt{Qwen3-4B} and \texttt{Qwen3-8B}~\citep{yang2025qwen3}. Math runs share unlabeled \texttt{OpenThoughts-30k}~\citep{guha2025openthoughts} (gold answers stripped for label-free runs); zero-test code runs train on unlabeled \texttt{KodCode-10K}~\citep{xu2025kodcode} (4B and 8B).
    \item \textbf{Baselines.} Shared LoRA ($r_{\text{LoRA}}{=}64, \alpha_{\text{LoRA}}{=}128$, all seven linear projections, \texttt{bf16})~\citep{hu2022lora}. Main tables report one canonical \textsc{C2W} checkpoint (step 75 for 4B/8B Non-Think and 4B Think/Code; step 50 for 8B Think/Code; full grid in Table~\ref{tab:sensitivity}) vs.\ Supervised SFT (GT), Offline Self-Think SFT (2{,}000 stripped self-generations), \textsc{OPSD}~\citep{zhao2026opsd} (GT), $\text{OP}^2\text{SD}$~\citep{ichihara2026op2sd}, \textsc{RENT}~\citep{prabhudesai2025rent}, \textsc{Intuitor}~\citep{zhao2026intuitor}, \textsc{TTRL}~\citep{zuo2025ttrl} ($G{=}8$), and Oracle \texttt{GRPO-GT}~\citep{shao2024deepseekmath} (Appendix~\ref{app:hyperparams}).
    \item \textbf{Benchmarks and metrics.} One vLLM~\citep{kwon2023vllm} + \texttt{math\_verify} + \texttt{EvalPlus}~\citep{liu2023evalplus} harness ($\text{temperature}{=}1.0, \text{top\_p}{=}0.8, \text{top\_k}{=}20$, max $8{,}192$ Non-Think / $16{,}384$ Think tokens, seed $42$), reporting \texttt{Avg@12} on \texttt{AIME24/25} and \texttt{HMMT25}, \texttt{Avg@4} on \texttt{MATH500}~\citep{hendrycks2021math}, \texttt{AMC23}, \texttt{HE+}, \texttt{MBPP+}, and \texttt{GPQA-Diamond}~\citep{rein2024gpqa} (198 questions), plus \texttt{Maj@N} and \texttt{Pass@N}.
\end{itemize}

\begin{table}[t]
\centering
\caption{\textbf{Main results on five competition math benchmarks and two zero-shot OOD code suites} (Non-Think mode, max 8{,}192 tokens; $^\dagger$uses ground-truth labels during training; all other methods use zero labels, external teachers, or unit tests). Within each scale, the top three scores per column are shown in \textcolor{weftred}{\textbf{red}}, \textcolor{weftgreen}{\textbf{green}}, and \textcolor{weftblue}{\textbf{blue}}. Zero-label \textsc{C2W} is first on 8 of 9 columns on both \texttt{Qwen3-4B} and \texttt{Qwen3-8B}, leading all label-free baselines by 3.33 to 5.81 points and Oracle \texttt{GRPO-GT} by 2.24 and 2.22 points.}
\label{tab:main}
\vspace{1pt}
\renewcommand{\arraystretch}{1.10}
\setlength{\tabcolsep}{4.6pt}
\setlength{\aboverulesep}{0pt}\setlength{\belowrulesep}{0pt}
\resizebox{\textwidth}{!}{%
\begin{tabular}{l|ccccc|l|ccc}
\wefttop
\multirow{2}{*}{\textbf{Method}} & \multicolumn{6}{c|}{\textbf{Competition Mathematics (5 Benchmarks)}} & \multicolumn{3}{c}{\textbf{Zero-Shot OOD Code}} \\
\cmidrule{2-10}
 & \textbf{AIME24 $\uparrow$} & \textbf{AIME25 $\uparrow$} & \textbf{HMMT25 $\uparrow$} & \textbf{MATH500 $\uparrow$} & \textbf{AMC23 $\uparrow$} & \textbf{Math 5-Avg $\uparrow$ ($\Delta$)} & \textbf{HE+ $\uparrow$} & \textbf{MBPP+ $\uparrow$} & \textbf{Code Avg $\uparrow$} \\
\hline
\multicolumn{10}{l}{\textit{\textbf{Panel A: Qwen3-4B (Non-Think)}}} \\
\hline
Qwen3-4B Base & \textcolor{weftblue}{\textbf{24.17}} & 20.83 & 10.83 & 83.30 & \textcolor{weftblue}{\textbf{70.62}} & 41.95 & \textcolor{weftblue}{\textbf{64.02}} & \textcolor{weftblue}{\textbf{64.95}} & 64.48 \\
Supervised SFT (GT)$^\dagger$ & 8.06 & 5.00 & 0.56 & 65.05 & 38.12 & 23.36 {\scriptsize\color{weftred} (-18.59)} & 60.98 & 62.63 & 61.80 \\
Offline Self-Think SFT & 14.17 & 13.06 & 7.78 & 79.05 & 55.62 & 33.94 {\scriptsize\color{weftred} (-8.01)} & 60.37 & 63.23 & 61.80 \\
OPSD~\citep{zhao2026opsd}$^\dagger$ & 21.67 & 18.61 & 11.11 & 84.25 & 66.25 & 40.38 {\scriptsize\color{weftred} (-1.57)} & 63.26 & 64.81 & 64.03 \\
$\text{OP}^2\text{SD}$~\citep{ichihara2026op2sd} & 20.28 & 19.44 & 10.00 & 83.65 & 67.50 & 40.17 {\scriptsize\color{weftred} (-1.78)} & 62.96 & 64.75 & 63.86 \\
RENT~\citep{prabhudesai2025rent} & 23.89 & 18.06 & \textcolor{weftblue}{\textbf{12.22}} & 82.90 & 65.62 & 40.54 {\scriptsize\color{weftred} (-1.41)} & 63.26 & 64.55 & 63.91 \\
Intuitor~\citep{zhao2026intuitor} & 23.06 & \textcolor{weftgreen}{\textbf{21.94}} & 10.83 & 83.75 & 65.00 & 40.92 {\scriptsize\color{weftred} (-1.03)} & 63.57 & 64.81 & 64.19 \\
TTRL~\citep{zuo2025ttrl} & 21.94 & \textcolor{weftblue}{\textbf{21.11}} & \textcolor{weftblue}{\textbf{12.22}} & \textcolor{weftgreen}{\textbf{85.05}} & 70.00 & \textcolor{weftblue}{\textbf{42.06}} {\scriptsize\color{weftgreen} (+0.11)} & 63.57 & \textcolor{weftred}{\textbf{65.81}} & \textcolor{weftblue}{\textbf{64.69}} \\
\hline
GRPO-GT (Oracle)$^\dagger$ & \textcolor{weftgreen}{\textbf{26.67}} & 20.56 & \textcolor{weftgreen}{\textbf{14.72}} & \textcolor{weftblue}{\textbf{84.85}} & \textcolor{weftgreen}{\textbf{71.88}} & \textcolor{weftgreen}{\textbf{43.74}} {\scriptsize\color{weftgreen} (+1.79)} & \textcolor{weftgreen}{\textbf{65.09}} & \textcolor{weftgreen}{\textbf{65.28}} & \textcolor{weftgreen}{\textbf{65.19}} \\
\hline
\textbf{\textsc{C2W} (Ours)} & \textcolor{weftred}{\textbf{29.44}} & \textcolor{weftred}{\textbf{24.17}} & \textcolor{weftred}{\textbf{15.00}} & \textcolor{weftred}{\textbf{86.90}} & \textcolor{weftred}{\textbf{74.38}} & \textcolor{weftred}{\textbf{45.98}} {\scriptsize\color{weftgreen} (+4.03)} & \textcolor{weftred}{\textbf{67.38}} & \textcolor{weftblue}{\textbf{64.95}} & \textcolor{weftred}{\textbf{66.16}} \\
\hline
\multicolumn{10}{l}{\textit{\textbf{Panel B: Qwen3-8B (Non-Think)}}} \\
\hline
Qwen3-8B Base & \textcolor{weftgreen}{\textbf{31.11}} & \textcolor{weftblue}{\textbf{20.28}} & \textcolor{weftgreen}{\textbf{11.67}} & 84.30 & \textcolor{weftgreen}{\textbf{73.12}} & \textcolor{weftblue}{\textbf{44.10}} & 67.99 & 69.64 & 68.81 \\
Offline Self-Think SFT & 23.06 & 16.11 & 9.72 & 80.45 & 65.00 & 38.87 {\scriptsize\color{weftred} (-5.23)} & 67.99 & 70.24 & 69.11 \\
OPSD~\citep{zhao2026opsd}$^\dagger$ & 26.94 & 20.00 & 10.83 & 83.05 & 66.88 & 41.54 {\scriptsize\color{weftred} (-2.56)} & \textcolor{weftblue}{\textbf{69.05}} & 70.11 & 69.58 \\
$\text{OP}^2\text{SD}$~\citep{ichihara2026op2sd} & 25.00 & 20.00 & 9.17 & 83.65 & 66.25 & 40.81 {\scriptsize\color{weftred} (-3.29)} & 68.75 & 70.97 & 69.86 \\
Intuitor~\citep{zhao2026intuitor} & 27.22 & \textcolor{weftgreen}{\textbf{20.83}} & 11.11 & 83.80 & 70.62 & 42.72 {\scriptsize\color{weftred} (-1.38)} & 68.90 & \textcolor{weftblue}{\textbf{71.16}} & \textcolor{weftblue}{\textbf{70.03}} \\
TTRL~\citep{zuo2025ttrl} & 27.78 & \textcolor{weftblue}{\textbf{20.28}} & \textcolor{weftblue}{\textbf{11.39}} & 84.30 & 70.00 & 42.75 {\scriptsize\color{weftred} (-1.35)} & 68.75 & 70.83 & 69.79 \\
RENT~\citep{prabhudesai2025rent} & 28.61 & 20.00 & \textcolor{weftblue}{\textbf{11.39}} & \textcolor{weftblue}{\textbf{85.05}} & \textcolor{weftblue}{\textbf{71.25}} & 43.26 {\scriptsize\color{weftred} (-0.84)} & \textcolor{weftgreen}{\textbf{69.21}} & \textcolor{weftred}{\textbf{71.36}} & \textcolor{weftgreen}{\textbf{70.28}} \\
\hline
GRPO-GT (Oracle)$^\dagger$ & \textcolor{weftblue}{\textbf{30.83}} & \textcolor{weftgreen}{\textbf{20.83}} & \textcolor{weftgreen}{\textbf{11.67}} & \textcolor{weftgreen}{\textbf{85.40}} & \textcolor{weftgreen}{\textbf{73.12}} & \textcolor{weftgreen}{\textbf{44.37}} {\scriptsize\color{weftgreen} (+0.27)} & 68.90 & 70.77 & 69.84 \\
\hline
\textbf{\textsc{C2W} (Ours)} & \textcolor{weftred}{\textbf{31.94}} & \textcolor{weftred}{\textbf{24.72}} & \textcolor{weftred}{\textbf{13.33}} & \textcolor{weftred}{\textbf{86.10}} & \textcolor{weftred}{\textbf{76.88}} & \textcolor{weftred}{\textbf{46.59}} {\scriptsize\color{weftgreen} (+2.49)} & \textcolor{weftred}{\textbf{69.66}} & \textcolor{weftgreen}{\textbf{71.23}} & \textcolor{weftred}{\textbf{70.44}} \\
\weftbot
\end{tabular}}
\vspace{-4pt}
\end{table}

\subsection{A1: Zero-Label \textsc{C2W} Surpasses RLIF and Oracle \texttt{GRPO-GT}}
\label{sec:main_results}

\begin{figure}[t]
\centering
{\phantomsubcaption\label{fig:hero_bars}}{\phantomsubcaption\label{fig:hero_frontier}}
\includegraphics[width=0.89\textwidth]{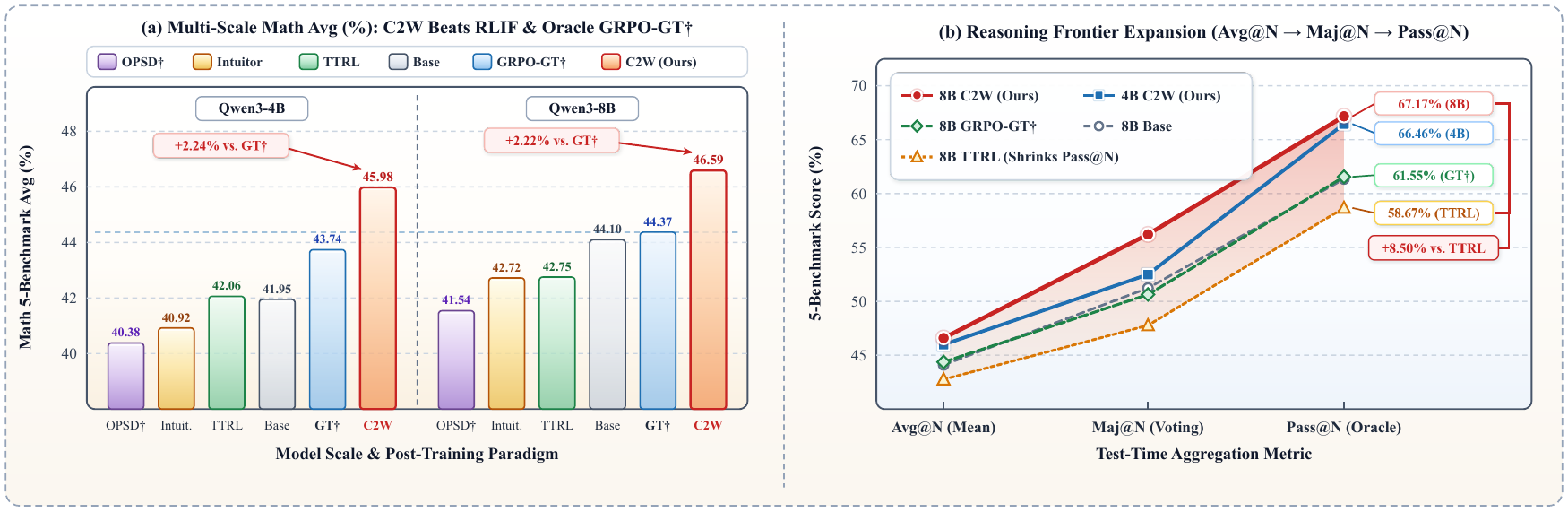}
\vspace{-2pt}
\caption{\textbf{Multi-scale competition math accuracy and \texttt{Pass@N} frontier expansion.} \textbf{(a)} On both \texttt{Qwen3-4B} (45.98) and \texttt{Qwen3-8B} (46.59), zero-label \textsc{C2W} outperforms self-distillation (\textsc{OPSD}$^\dagger$), fast-mode RLIF (\textsc{Intuitor}, \textsc{TTRL}), and supervised Oracle \texttt{GRPO-GT}$^\dagger$ ($+2.24$ and $+2.22$), with \texttt{4B C2W} scoring 1.61 points above \texttt{8B GRPO-GT}$^\dagger$ (44.37, dashed line). \textbf{(b)} Majority-voting \textsc{TTRL} lowers 8B \texttt{Pass@N} by 2.68 points, whereas \textsc{C2W} raises \texttt{Pass@N} by 7.27 points on 4B and 5.82 on 8B ($+8.50$ over \textsc{TTRL}).}
\label{fig:hero}
\vspace{-6pt}
\end{figure}

If deliberative verification is already latent in $\pi_\theta$, compiling it online should break the fast-mode RLIF ceiling without external labels. In Table~\ref{tab:main} and Figure~\ref{fig:hero_bars}, one canonical \textsc{C2W} checkpoint ranks first on 8 of 9 math and code columns on both \texttt{Qwen3-4B} (Math 5-Avg $41.95{\to}45.98$, $+4.03$; Code Avg $64.48{\to}66.16$) and \texttt{Qwen3-8B} ($44.10{\to}46.59$, $+2.49$; Code Avg $68.81{\to}70.44$), leading Offline Self-Think SFT by 7.72--12.04 points, $\text{OP}^2\text{SD}$/\textsc{OPSD} by 5.05--5.81 points, and fast-mode RLIF (\textsc{Intuitor}, \textsc{RENT}, \textsc{TTRL}) by 3.33--5.44 points. Unlike \citet{zhao2026intuitor}, where zero-label RLIF trails supervised RL on math, \textsc{C2W} surpasses Oracle \texttt{GRPO-GT} by 2.24 points on 4B and 2.22 on 8B, lifting zero-label \texttt{4B C2W} ($45.98$) 1.61 points above twice-as-large supervised \texttt{8B GRPO-GT} ($44.37$): when all eight fast rollouts fail ($k{=}0$), \texttt{GRPO-GT} receives zero gradient, whereas Same-Weight Self-LUFFY injects a verified derivation (per-benchmark training trajectories against supervised and label-free baselines—including \textsc{U-OPSD}~\citep{li2026uopsd}—appear in Figure~\ref{fig:train_curves_grid}).

Nor does this gain come from sharpening existing modes at the expense of exploration. On \texttt{Qwen3-8B}, fast-mode RLIF edges up OOD code ($+0.98$ to $+1.47$) yet loses 0.84--1.38 points on competition math because plurality voting locks in wrong consensus: across 90 Olympiads ($N{=}1{,}080$, Figure~\ref{fig:sep_mw}), \texttt{8B TTRL} doubles $12/12$ unanimous-wrong traps ($12{\to}24$) and lowers \texttt{Pass@N} by 2.68 points ($61.35{\to}58.67$; Figure~\ref{fig:hero_frontier}). Rescuing $k{\le}3$ prompts eliminates all $12/12$ wrong traps ($0$), achieves the sharpest Mann--Whitney U consensus separation ($U{=}194{,}168,\, p{=}2.0{\times}10^{-112},\, r{=}0.861$), and raises \texttt{Pass@N} to 66.46 on 4B ($+7.27$) and 67.17 on 8B ($+5.82$, $+8.50$ over \texttt{TTRL}; Olympiad \texttt{Pass@12} $+10.0$--$13.4$ points, Table~\ref{tab:budget_detail}).

\begin{table}[t]
\centering
\caption{\textbf{Zero-shot OOD PhD science transfer on \texttt{GPQA-Diamond}}~\citep{rein2024gpqa} (198 questions, \texttt{Avg@4}, Non-Think; math-trained checkpoints with zero science training data; top three zero-label scores in \textcolor{weftred}{\textbf{red}}, \textcolor{weftgreen}{\textbf{green}}, and \textcolor{weftblue}{\textbf{blue}}; full three-discipline breakdown in Table~\ref{tab:gpqa_full}). \textsc{C2W} is first on all four zero-label columns, beats Oracle \texttt{GRPO-GT} on 4B Physics (59.01 vs.\ 58.72), and ranks first overall on 8B (50.51 vs.\ 47.85 Oracle; Physics 67.44).}
\label{tab:gpqa}
\vspace{1pt}
\renewcommand{\arraystretch}{1.12}
\setlength{\tabcolsep}{7pt}
\setlength{\aboverulesep}{0pt}\setlength{\belowrulesep}{0pt}
\resizebox{0.96\textwidth}{!}{%
\begin{tabular}{l|lc|lc}
\wefttop
\multirow{2}{*}{\textbf{Method (Zero-Label, Math-Trained)}} & \multicolumn{2}{c|}{\textbf{Qwen3-4B (Non-Think)}} & \multicolumn{2}{c}{\textbf{Qwen3-8B (Non-Think)}} \\
\cmidrule{2-5}
 & \textbf{Avg@4 $\uparrow$ ($\Delta$)} & \textbf{Physics $\uparrow$ \scriptsize{(86 Qs)}} & \textbf{Avg@4 $\uparrow$ ($\Delta$)} & \textbf{Physics $\uparrow$ \scriptsize{(86 Qs)}} \\
\hline
Base (Unadapted) & 44.32 & \textcolor{weftblue}{\textbf{54.36}} & 48.48 & 62.79 \\
Offline Self-Think SFT & 44.70 {\scriptsize\color{weftgreen} (+0.38)} & 54.07 & 47.60 {\scriptsize\color{weftred} (-0.88)} & 61.34 \\
TTRL~\citep{zuo2025ttrl} & \textcolor{weftblue}{\textbf{45.20}} {\scriptsize\color{weftgreen} (+0.88)} & \textcolor{weftgreen}{\textbf{55.52}} & \textcolor{weftblue}{\textbf{49.49}} {\scriptsize\color{weftgreen} (+1.01)} & \textcolor{weftblue}{\textbf{64.83}} \\
$\text{OP}^2\text{SD}$~\citep{ichihara2026op2sd} & \textcolor{weftgreen}{\textbf{45.45}} {\scriptsize\color{weftgreen} (+1.13)} & 54.07 & \textcolor{weftgreen}{\textbf{50.00}} {\scriptsize\color{weftgreen} (+1.52)} & \textcolor{weftgreen}{\textbf{65.12}} \\
\hline
\textbf{\textsc{C2W} (Ours)} & \textcolor{weftred}{\textbf{46.34}} {\scriptsize\color{weftgreen} (+2.02)} & \textcolor{weftred}{\textbf{59.01}} & \textcolor{weftred}{\textbf{50.51}} {\scriptsize\color{weftgreen} (+2.03)} & \textcolor{weftred}{\textbf{67.44}} \\
\hline
\multicolumn{5}{l}{\textit{\scriptsize\color{gray!80!black} Privileged Ground-Truth References ($^\dagger$uses GT math labels during training)}} \\
\hline
{\color{black!80}OPSD~\citep{zhao2026opsd}$^\dagger$ \scriptsize{(GT)}} & 45.20 {\scriptsize\color{weftgreen} (+0.88)} & 54.65 & 47.47 {\scriptsize\color{weftred} (-1.01)} & 58.43 \\
{\color{black!80}GRPO-GT (Oracle)$^\dagger$ \scriptsize{(GT)}} & 47.22 {\scriptsize\color{weftgreen} (+2.90)} & 58.72 & 47.85 {\scriptsize\color{weftred} (-0.63)} & 59.30 \\
\weftbot
\end{tabular}}
\vspace{-5pt}
\end{table}
\begin{figure}[t]
\centering
{\phantomsubcaption\label{fig:gpqa_bars}}{\phantomsubcaption\label{fig:think16k_pareto}}
\includegraphics[width=0.89\textwidth]{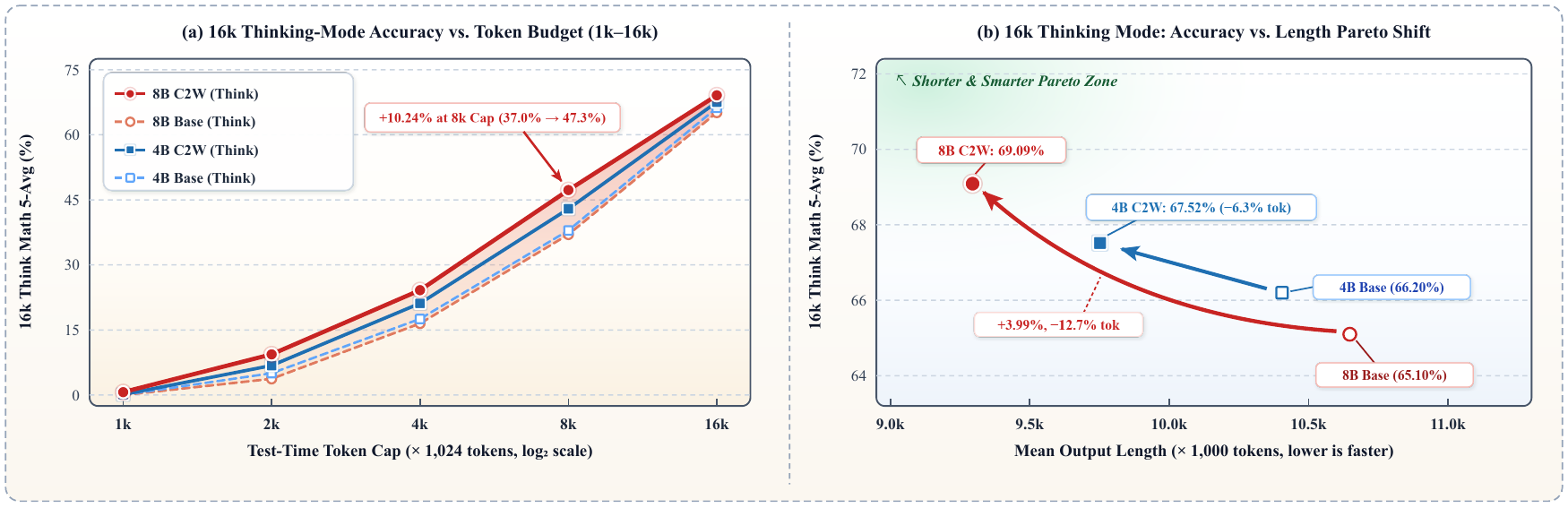}
\vspace{-2pt}
\caption{\textbf{Token-budget scaling and accuracy--length trade-off in 16k Thinking Mode.} \textbf{(a)} \textsc{C2W} leads Base across all $1\text{k}$--$16\text{k}$ token caps, adding 10.24 points on 8B at the 8k cap ($37.01{\to}47.25$) and 3.99 points at 16k ($65.10{\to}69.09$). \textbf{(b)} Both 4B ($66.20{\to}67.52$, surpassing \texttt{8B Base Think}) and 8B ($65.10{\to}69.09$) move up and left, raising accuracy while cutting mean output length by 6.3\% and 12.7\%.}
\label{fig:gpqa_think16k}
\vspace{-6pt}
\end{figure}

\subsection{A2: Science Transfer, Concise 16k Thinking, and Zero-Test Code}
\label{sec:generality}

Scoring our math-trained checkpoints zero-shot on \texttt{GPQA-Diamond} without any science training prompts tests whether \textsc{C2W} improves general scientific deduction rather than math templates (Table~\ref{tab:gpqa}; full three-discipline breakdown in Table~\ref{tab:gpqa_full}). \textsc{C2W} sweeps all four zero-label columns across both scales. On \texttt{Qwen3-8B}, ground-truth \texttt{GRPO-GT} slips 0.63 points below Base (Physics $-3.49$), whereas zero-label \textsc{C2W} ranks first overall at 50.51 ($+2.03$ over Base, $+2.66$ over \texttt{GRPO-GT}) and lifts Physics by 4.65 points to 67.44 ($+8.14$ over \texttt{GRPO-GT}). On \texttt{4B}, \textsc{C2W} leads every label-free baseline ($46.34$, $+2.02$) and surpasses \texttt{GRPO-GT} on Physics ($59.01$ vs.\ $58.72$) and \texttt{Maj@4} ($50.51$, matching \texttt{8B Base}).

\begin{table}[t]
\centering
\caption{\textbf{Generalization to 16k Thinking Mode (top) and zero-unit-test code evolution (bottom).} In 16k Thinking Mode, \textsc{C2W} raises math accuracy ($+1.32$ on 4B, above \texttt{8B Base Think}; $+3.99$ on 8B to 69.09) and OOD code ($+3.80$ and $+5.07$) while cutting mean output length by 6.3\% and 12.7\%. Trained on unlabeled \texttt{KodCode-10K} with zero tests and zero math ($^\ddagger$fence-normalized EvalPlus extraction), \textsc{C2W} improves every code and cross-domain math metric on both scales (best per scale in \textcolor{weftred}{\textbf{red}}).}
\label{tab:think16k}
\vspace{1pt}
\renewcommand{\arraystretch}{1.10}
\setlength{\tabcolsep}{4.0pt}
\resizebox{\textwidth}{!}{%
\begin{tabular}{l|ccccc|lccc}
\wefttop
\textbf{Model (16k Thinking Mode)} & \textbf{AIME24 $\uparrow$} & \textbf{AIME25 $\uparrow$} & \textbf{HMMT25 $\uparrow$} & \textbf{MATH500 $\uparrow$} & \textbf{AMC23 $\uparrow$} & \textbf{Math 5-Avg $\uparrow$ ($\Delta$)} & \textbf{Pass@N $\uparrow$} & \textbf{OOD Code $\uparrow$ ($\Delta$)} & \textbf{Mean Tok $\downarrow$ ($\Delta$)} \\
\hline
Qwen3-4B Base (Think 16k) & 60.56 & 48.33 & 36.11 & 93.50 & 92.50 & 66.20 & 80.20 & 65.81 & 10{,}405 \\
\textbf{Qwen3-4B \textsc{C2W} (Ours)} & \textcolor{weftred}{\textbf{63.06}} & \textcolor{weftred}{\textbf{52.78}} & 35.56 & \textcolor{weftred}{\textbf{93.70}} & \textcolor{weftred}{\textbf{92.50}} & \textcolor{weftred}{\textbf{67.52}} {\scriptsize\color{weftgreen} (+1.32)} & \textcolor{weftred}{\textbf{82.19}} & \textcolor{weftred}{\textbf{69.61}} {\scriptsize\color{weftgreen} (+3.80)} & \textcolor{weftred}{\textbf{9{,}752}} {\scriptsize\color{weftgreen} (-6.3\%)} \\
\hline
Qwen3-8B Base (Think 16k) & 59.44 & 48.61 & 32.22 & 94.60 & 90.62 & 65.10 & 79.61 & 69.90 & 10{,}648 \\
\textbf{Qwen3-8B \textsc{C2W} (Ours)} & \textcolor{weftred}{\textbf{66.67}} & \textcolor{weftred}{\textbf{55.28}} & \textcolor{weftred}{\textbf{35.56}} & \textcolor{weftred}{\textbf{94.80}} & \textcolor{weftred}{\textbf{93.12}} & \textcolor{weftred}{\textbf{69.09}} {\scriptsize\color{weftgreen} (+3.99)} & \textcolor{weftred}{\textbf{82.89}} & \textcolor{weftred}{\textbf{74.97}} {\scriptsize\color{weftgreen} (+5.07)} & \textcolor{weftred}{\textbf{9{,}295}} {\scriptsize\color{weftgreen} (-12.7\%)} \\
\weftbot
\end{tabular}}
\vspace{2.5pt}
\resizebox{\textwidth}{!}{%
\begin{tabular}{l|ccc|c|c}
\wefttop
\textbf{Zero-Unit-Test Code Evolution (\texttt{KodCode-10K})} & \textbf{HE+ $\uparrow$ ($\Delta$)} & \textbf{MBPP+ $\uparrow$ ($\Delta$)} & \textbf{Code Avg $\uparrow$ ($\Delta$)} & \textbf{Math 5-Avg $\uparrow$ (Cross-Domain)} & \textbf{Unit Tests / Math Data} \\
\hline
Qwen3-4B Base & 64.02 & 64.95 & 64.48 & 41.95 & None \\
\textbf{Qwen3-4B \textsc{C2W} (Ours)} & \textcolor{weftred}{\textbf{64.33}} {\scriptsize\color{weftgreen} (+0.31)} & \textcolor{weftred}{\textbf{66.27}} {\scriptsize\color{weftgreen} (+1.32)} & \textcolor{weftred}{\textbf{65.30}} {\scriptsize\color{weftgreen} (+0.82)} & \textcolor{weftred}{\textbf{43.46}} {\scriptsize\color{weftgreen} (+1.51)} & \textbf{Zero / Zero} \\
\hline
Qwen3-8B Base$^\ddagger$ & 77.29 & 71.16 & 74.22 & 42.72 & None \\
\textbf{Qwen3-8B \textsc{C2W} (Ours)}$^\ddagger$ & \textcolor{weftred}{\textbf{80.03}} {\scriptsize\color{weftgreen} (+2.74)} & \textcolor{weftred}{\textbf{72.42}} {\scriptsize\color{weftgreen} (+1.26)} & \textcolor{weftred}{\textbf{76.22}} {\scriptsize\color{weftgreen} (+2.00)} & \textcolor{weftred}{\textbf{43.88}} {\scriptsize\color{weftgreen} (+1.16)} & \textbf{Zero / Zero} \\
\weftbot
\end{tabular}}
\vspace{-4pt}
\end{table}

Does \textsc{C2W} still help when the policy already thinks for up to 16{,}384 tokens at test time? Applying comparative multi-chain auditing in 16k Thinking Mode ($86.9\%$ completion, $28.9\%$ rescue on 8B; Table~\ref{tab:think16k} top and Figure~\ref{fig:gpqa_think16k}), \texttt{4B C2W} reaches 67.52 on math ($+1.32$, 2.42 points above \texttt{8B Base Think} at 65.10) and adds 3.80 on OOD code (\texttt{HE+} $+4.88$, \texttt{MBPP+} $+2.71$). Scaling to \texttt{8B C2W} lifts math by 3.99 points to 69.09 across all five contests and OOD code by 5.07 points (\texttt{HE+} $+6.70$ to 76.52; 78.05 at step 75, Table~\ref{tab:sensitivity}), while cutting mean length by 6.3\% on 4B and 12.7\% on 8B ($10{,}648{\to}9{,}295$ tokens; Figure~\ref{fig:think16k_pareto})—lifting 8B accuracy at the 8k cap by 10.24 points ($37.01{\to}47.25$, Figure~\ref{fig:gpqa_bars}; $+18.75$ on \texttt{AMC23}, Figure~\ref{fig:per_bench_budget}). Training on unlabeled \texttt{KodCode-10K} with zero tests and zero math (Table~\ref{tab:think16k} bottom) likewise lifts every metric on both scales: \texttt{4B} gains 0.82 on code ($+1.32$ \texttt{MBPP+}) and 1.51 on math, while \texttt{8B} gains 2.74 on \texttt{HE+} ($77.29{\to}80.03$; $80.34$ at step 75), 1.26 on \texttt{MBPP+}, and 1.16 on math ($42.72{\to}43.88$).

\begin{figure}[t]
\centering
{\phantomsubcaption\label{fig:probe_acc}}{\phantomsubcaption\label{fig:probe_harm}}
\includegraphics[width=0.89\textwidth]{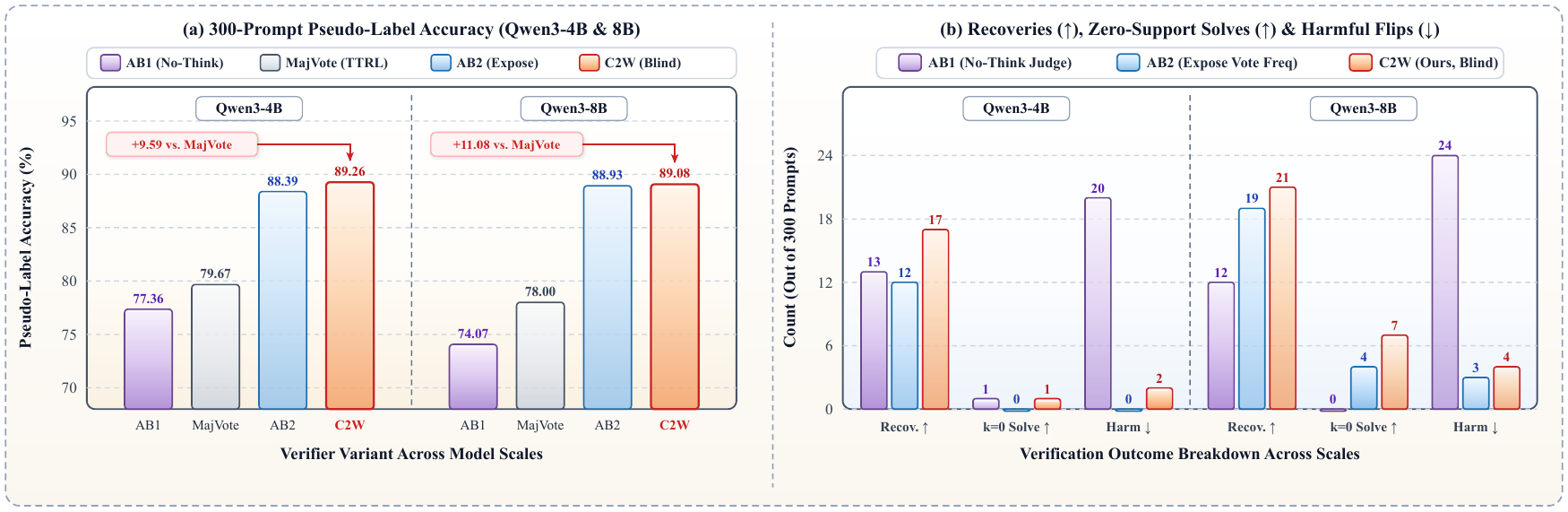}
\vspace{-2pt}
\caption{\textbf{Deliberative verification accuracy and flip breakdown on 300 held-out prompts (\texttt{Qwen3-4B} and \texttt{Qwen3-8B}).} \textbf{(a)} Fast non-thinking judging (\texttt{AB1}) falls below majority voting on both 4B and 8B, whereas blind deliberative auditing (\textsc{C2W}) ranks first on both scales ($+9.59$ and $+11.08$ points over majority voting). \textbf{(b)} \texttt{AB1} makes 20--24 harmful flips; blind shuffling (\textsc{C2W}) leads on majority-wrong recoveries ($+42\%$ over vote-exposed \texttt{AB2} on 4B, $17/58$ vs.\ $12/58$) and resolves up to 22.6\% of $k{=}0$ failures ($7/31$ on 8B).}
\label{fig:audit_probe}
\vspace{-6pt}
\end{figure}

\subsection{A3: The Gains Come from Blind Deliberation}
\label{sec:probe}

Before crediting blind deliberative auditing, we have to clear two simpler suspects: judging rollouts in fast mode without thinking tokens (\texttt{AB1}), and letting the thinking auditor see candidate vote counts and popularity rank (\texttt{AB2}). Evaluating both on 300 held-out prompts across frozen \texttt{Qwen3-4B} and \texttt{Qwen3-8B} (Figure~\ref{fig:audit_probe}; Table~\ref{tab:diag_probe}) rules them out. First, fast non-thinking self-judging (\texttt{AB1}) is worse than not auditing at all on both scales, falling below majority voting on 4B ($79.67{\to}77.36$) and 8B ($78.00{\to}74.07$) by committing 20 and 24 harmful flips at 25.5\% and 23.1\% precision. Enabling deliberative thinking (\textsc{C2W}) cuts harmful flips to 2 and 4 ($6$--$10\times$ fewer) and ranks first on both scales ($89.26$ and $89.08$). Second, exposing vote counts (\texttt{AB2}) pulls the auditor toward popular wrong answers: stripping vote counts and shuffling candidate order (\textsc{C2W}) raises majority-wrong recoveries by 42\% on 4B ($17/58$ vs.\ $12/58$) and reaches 33.9\% recovery ($21/62$, $75.0\%$ flip precision) plus 22.6\% zero-support ($k{=}0$) solves ($7/31$ vs.\ $4/31$) on 8B. Meanwhile, $8/8$-unanimous groups reach 97.5\% and 96.9\% ground-truth accuracy on 4B and 8B, validating our unanimity gate.

\begin{table}[t]
\centering
\caption{\textbf{Design-space and component ablations on \texttt{Qwen3-4B}} (top three per column in \textcolor{weftred}{\textbf{red}}, \textcolor{weftgreen}{\textbf{green}}, and \textcolor{weftblue}{\textbf{blue}}; $\Delta$ relative to Full \textsc{C2W}). Replacing mixed-policy RL with token-level KL distillation (b--c), adding a KL penalty $\beta{>}0$ (d), or removing any component (e--g) lowers math accuracy by 3.35 to 7.04 points, whereas scaling rescue ($k_{\max}{=}0{\to}1{\to}3$) with KL-free DAPO rises from 40.82 to 45.98.}
\label{tab:ablation}
\vspace{1pt}
\renewcommand{\arraystretch}{1.12}
\setlength{\tabcolsep}{3.6pt}
\setlength{\aboverulesep}{0pt}\setlength{\belowrulesep}{0pt}
\resizebox{\textwidth}{!}{%
\begin{tabular}{c|l|cccc|ccccc|cc|cc}
\wefttop
\multirow{2}{*}{\textbf{Num.}} & \multirow{2}{*}{\textbf{Design / Ablation Variant (\texttt{Qwen3-4B})}} & \multicolumn{4}{c|}{\textbf{Component Setting}} & \multicolumn{7}{c|}{\textbf{Competition Mathematics}} & \multicolumn{2}{c}{\textbf{OOD Code}} \\
\cmidrule{3-15}
 & & \textbf{\scriptsize Think} & \textbf{\scriptsize Blind} & \textbf{\scriptsize LUFFY} & \textbf{\scriptsize DAPO} & \textbf{\scriptsize A24 $\uparrow$} & \textbf{\scriptsize A25 $\uparrow$} & \textbf{\scriptsize H25 $\uparrow$} & \textbf{\scriptsize M500 $\uparrow$} & \textbf{\scriptsize AMC $\uparrow$} & \textbf{\scriptsize Avg $\uparrow$} & \textbf{\scriptsize $\Delta$} & \textbf{\scriptsize HE+ $\uparrow$} & \textbf{\scriptsize MBPP+ $\uparrow$} \\
\hline
(a) & Qwen3-4B Base (Unadapted) & \xmark & \xmark & \xmark & \xmark & 24.17 & 20.83 & 10.83 & 83.30 & 70.62 & 41.95 & {\scriptsize\color{weftred} (-4.03)} & 64.02 & 64.95 \\
\hline
(b) & Audit $+$ Token Reverse-KL Distill. & \cmgray & \cmgray & \xmark & \xmark & 20.28 & 18.61 & 11.94 & 82.00 & 61.88 & 38.94 & {\scriptsize\color{weftred} (-7.04)} & 64.33 & 64.35 \\
(c) & Audit $+$ Token Forward-KL Distill. & \cmgray & \cmgray & \xmark & \xmark & 24.72 & 20.28 & \textcolor{weftgreen}{\textbf{14.72}} & 81.55 & \textcolor{weftblue}{\textbf{71.88}} & 42.63 & {\scriptsize\color{weftred} (-3.35)} & 62.50 & 61.38 \\
(d) & \textsc{C2W} $+$ KL Penalty ($\beta{>}0$) & \cmgray & \cmgray & \cmgray & \xmark & 24.44 & 20.28 & 11.39 & 83.80 & 66.25 & 41.23 & {\scriptsize\color{weftred} (-4.75)} & 64.33 & 65.34 \\
\hline
(e) & \texttt{AB3}: w/o Self-LUFFY ($k_{\max}{=}0$) & \cmgray & \cmgray & \xmark & \xmark & 21.39 & 18.33 & 11.39 & 83.60 & 69.38 & 40.82 & {\scriptsize\color{weftred} (-5.16)} & 64.48 & \textcolor{weftgreen}{\textbf{65.61}} \\
(f) & \texttt{AB1}: w/o Thinking Audit (No-Think) & \xmark & \cmgray & \cmgray & \xmark & 23.06 & 20.00 & 10.28 & 83.80 & 69.38 & 41.30 & {\scriptsize\color{weftred} (-4.68)} & \textcolor{weftblue}{\textbf{65.09}} & 64.09 \\
(g) & \texttt{AB2}: w/o Blind Shuffling (Expose) & \cmgray & \xmark & \cmgray & \xmark & 24.44 & 23.06 & 12.50 & 84.95 & 66.88 & 42.37 & {\scriptsize\color{weftred} (-3.61)} & \textcolor{weftgreen}{\textbf{65.40}} & \textcolor{weftblue}{\textbf{65.48}} \\
\hline
(h) & \textsc{C2W}-GRPO (Vanilla GRPO, $k_{\max}{=}1$) & \cmgray & \cmgray & \cmgray & \xmark & \textcolor{weftblue}{\textbf{27.50}} & \textcolor{weftblue}{\textbf{23.61}} & 12.50 & \textcolor{weftgreen}{\textbf{86.80}} & \textcolor{weftgreen}{\textbf{73.12}} & \textcolor{weftblue}{\textbf{44.71}} & {\scriptsize\color{weftred} (-1.27)} & 63.41 & \textcolor{weftred}{\textbf{66.07}} \\
(i) & \textsc{C2W}-GRPO (Vanilla GRPO, $k_{\max}{=}3$) & \cmgray & \cmgray & \cmgray & \xmark & \textcolor{weftgreen}{\textbf{27.78}} & \textcolor{weftgreen}{\textbf{23.89}} & \textcolor{weftblue}{\textbf{13.06}} & \textcolor{weftblue}{\textbf{85.80}} & \textcolor{weftgreen}{\textbf{73.12}} & \textcolor{weftgreen}{\textbf{44.73}} & {\scriptsize\color{weftred} (-1.25)} & 64.18 & 65.41 \\
\hline
(j) & \textbf{Full \textsc{C2W} (Ours: DAPO, $k_{\max}{=}3, \beta{=}0$)} & \cmark & \cmark & \cmark & \cmark & \textcolor{weftred}{\textbf{29.44}} & \textcolor{weftred}{\textbf{24.17}} & \textcolor{weftred}{\textbf{15.00}} & \textcolor{weftred}{\textbf{86.90}} & \textcolor{weftred}{\textbf{74.38}} & \textcolor{weftred}{\textbf{45.98}} & --- & \textcolor{weftred}{\textbf{67.38}} & 64.95 \\
\weftbot
\end{tabular}}
\vspace{-8pt}
\end{table}
\begin{figure}[t]
\centering
{\phantomsubcaption\label{fig:dyn_traj}}{\phantomsubcaption\label{fig:dyn_len}}{\phantomsubcaption\label{fig:dyn_coev}}
\includegraphics[width=0.89\textwidth]{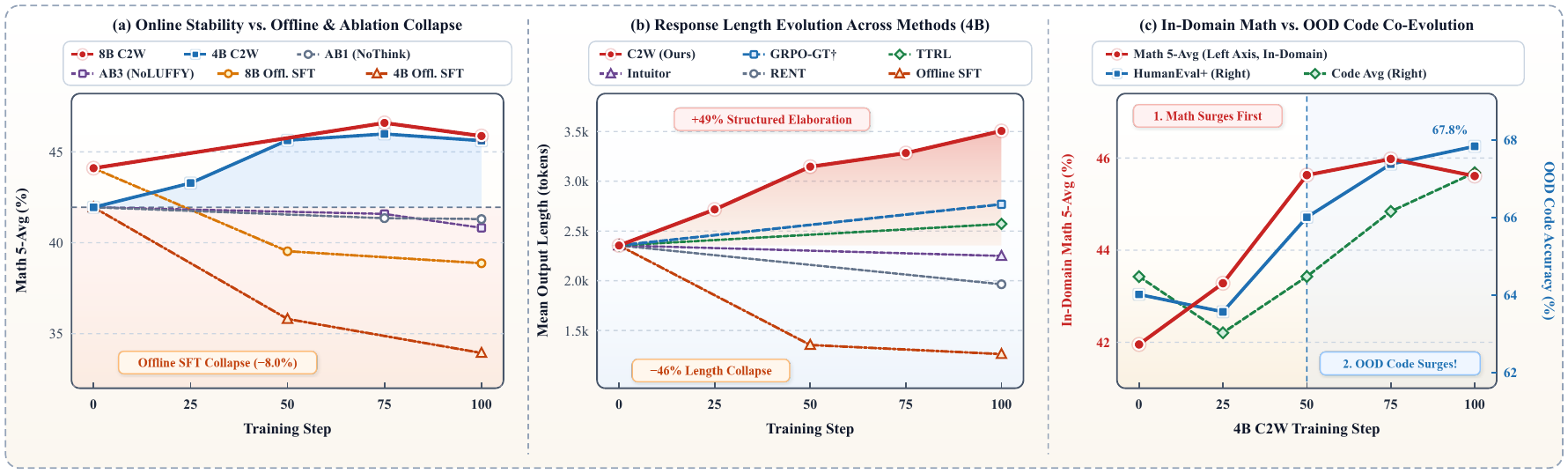}
\vspace{-2pt}
\caption{\textbf{Online training trajectories, response length evolution, and staged math-to-code transfer.} \textbf{(a)} Online 4B and 8B \textsc{C2W} improve steadily, whereas component ablations (\texttt{AB1}, \texttt{AB3}) and Offline Self-Think SFT lose 5.2 to 8.0 points. \textbf{(b)} \textsc{C2W} elaborates reasoning length by $+49\%$, whereas \textsc{Intuitor}/\textsc{RENT} shrink slightly and Offline SFT collapses by $-46\%$. \textbf{(c)} On 4B \textsc{C2W}, competition math rises over steps 0--50, followed by OOD code (\texttt{HE+} 67.8, \texttt{Code Avg} 67.2) through step 100.}
\label{fig:dynamics}
\vspace{-6pt}
\end{figure}

\subsection{A4: Ablations, Training Dynamics, and Compute Cost}
\label{sec:ablation}

What else does \textsc{C2W} depend on? Hardly on the DAPO clipper alone: replacing DAPO and $k_{\max}{=}3$ with vanilla sequence-mean GRPO and $k_{\max}{=}1$ (\textsc{C2W}-GRPO, Table~\ref{tab:ablation} row h; Table~\ref{tab:sensitivity}) already reaches 44.71 on 4B and 45.39 on 8B, beating Oracle \texttt{GRPO-GT} on both scales ($43.74$ and $44.37$). By contrast, replacing mixed-policy RL with online token-level KL distillation on the exact same audited traces fails—reverse KL falls 7.04 points to 38.94 and forward KL stalls at 42.63 while dropping \texttt{MBPP+} to 61.38 (rows b--c, confirming Remark~\ref{rem:shaping})—and adding a KL penalty $\beta{>}0$ costs 4.75 points ($41.23$, row d). Removing Self-LUFFY (\texttt{AB3}, $-5.16$), deliberative thinking (\texttt{AB1}, $-4.68$), or blind shuffling (\texttt{AB2}, $-3.61$) each degrades math accuracy sharply (rows e--g), whereas scaling rescue ($k_{\max}{=}0{\to}1{\to}3$) with KL-free DAPO climbs steadily from 40.82 to 45.98 (rows e, h--j; three-axis configuration view in Figure~\ref{fig:config_ablations}).

Tracking checkpoints across training steps confirms online stability (Figure~\ref{fig:dynamics}). Offline Self-Think SFT collapses in both accuracy ($-8.01$ on 4B, $-5.23$ on 8B) and generation length ($-46\%$ and $-40\%$, Figures~\ref{fig:dyn_traj}--\ref{fig:dyn_len}), whereas online \textsc{C2W} climbs smoothly without reward hacking (stationary skip and rescue rates across all three regimes, Figure~\ref{fig:telemetry}) and elaborates reasoning length by $+49\%$ rather than shrinking like \textsc{Intuitor} and \textsc{RENT}. Dual-domain tracking on 4B (Figure~\ref{fig:dyn_coev}) also reveals staged transfer: math rises steeply over steps $0$--$50$, after which OOD code (\texttt{HE+} $67.84$, \texttt{Code Avg} $67.16$) climbs through step 100. All of this stays affordable: unanimity skipping bypasses 44.1\%--48.8\% of prompts, keeping full 8B training at 17.01 GPU-hours—within 16.8\% of fast-mode \textsc{TTRL} ($14.55$h) and faster than \textsc{Intuitor} ($17.57$h) and \textsc{RENT} ($17.68$h; Table~\ref{tab:hyperparams})—while leading \texttt{GRPO-GT} at 4k and 8k token caps (Figure~\ref{fig:dyn_budget}).

\section{Related Work}
\label{sec:related}

\paragraph{Outcome-verified RL and fast-mode RLIF.}
\textsc{GRPO}~\citep{shao2024deepseekmath} and \textsc{DAPO}~\citep{yu2025dapo} power frontier reasoning models~\citep{guo2025deepseekr1,yang2025qwen3} via gold answers or test suites. Label-free RLIF substitutes fast-mode statistics—majority voting (\textsc{TTRL};~\citealp{zuo2025ttrl,wang2023selfconsistency}), self-certainty (\textsc{Intuitor};~\citealp{zhao2026intuitor}), or entropy (\textsc{RENT};~\citealp{prabhudesai2025rent})—yet all three stall below Base on \texttt{Qwen3-4B/8B} math and shrink \texttt{Pass@N}; \textsc{C2W} steps outside fast rollouts via deliberative auditing (+3.3 to +5.4 points).

\paragraph{Self-distillation, off-policy guidance, and verification asymmetry.}
\textsc{STaR}~\citep{zelikman2022star} filters rationales with gold labels, while \textsc{OPSD}~\citep{zhao2026opsd} and $\text{OP}^2\text{SD}$~\citep{ichihara2026op2sd} match token logits without error verification, trailing \textsc{C2W} by over 5 points. \textsc{LUFFY}~\citep{yan2025luffy} rescues $k{=}0$ prompts using an external \texttt{DeepSeek-R1} teacher; \textsc{C2W} closes the loop on $\pi_\theta$'s own audited derivations. Finally, test-time verification scales better than fast generation~\citep{lightman2024lets,snell2025scaling} yet suffers from popularity sycophancy~\citep{sharma2024sycophancy}; \textsc{C2W} debiases deliberation via blind shuffling and compiles it permanently into fast weights.

\section{Conclusion}
\label{sec:conclusion}

Much of the verification signal that label-free reasoning RL seems to lack is already inside the policy; it only needs deliberative thinking and blind presentation to be read cleanly. \textsc{C2W} reads that signal on ambiguous prompts while skipping unanimous ones, consolidating verified derivations via Same-Weight Self-LUFFY and KL-free DAPO. With zero labels, teachers, or tests, it surpasses all eight baselines on \texttt{Qwen3-4B/8B} math and code, expands \texttt{Pass@N} by up to 7.27 points, leads 8B \texttt{GPQA-Diamond} (50.51\%), and generalizes to concise 16k Thinking and zero-test coding.

\newpage


\newpage
\appendix
\setcounter{table}{0}
\renewcommand{\thetable}{A\arabic{table}}
\setcounter{figure}{0}
\renewcommand{\thefigure}{A\arabic{figure}}

\section*{Contents of Appendix}
\begin{itemize}[leftmargin=1.6em, itemsep=2pt, topsep=2pt]
    \item \textbf{Appendix~\ref{app:proof}:} Formal Proof of Proposition~\ref{prop:lockin} and Summary of Notation (Table~\ref{tab:notation}).
    \item \textbf{Appendix~\ref{app:hyperparams}:} Exact Training Hyperparameters, Wall-Clock GPU-Hours, and Step/Optimizer Sensitivity (Tables~\ref{tab:hyperparams}--\ref{tab:sensitivity}).
    \item \textbf{Appendix~\ref{app:details}:} Verification Audit Diagnostic, Olympiad Consensus Separation, Live Online Telemetry, Per-Benchmark Training Curves, Configuration Ablations, and Per-Split Breakdowns (Tables~\ref{tab:diag_probe}--\ref{tab:gpqa_full}; Figures~\ref{fig:separation_mw}--\ref{fig:config_ablations}).
    \item \textbf{Appendix~\ref{app:prompts}:} Verbatim Blind Deliberative Self-Audit Prompts, Clean-Solution Gate Rules, and Baseline Protocols.
\end{itemize}

\section{Formal Proof and Summary of Notation}
\label{app:proof}

\subsection{Proof of Proposition~\ref{prop:lockin}}
\begin{proof}
Let $(N_{\text{gold}}, N_w, N_{\text{other}})$ denote the multinomial counts among $G$ i.i.d.\ fast rollouts placing probabilities $q \in (0, \tfrac{1}{2})$ on $a_{\text{gold}}$ and $p_w > q$ on $a_w$.
\emph{Part (i):} By the strong law of large numbers, $N_w/G \to p_w$ and $N_v/G \to p_v \le \max(q, 1-p_w-q)$ almost surely; if $p_w$ is the strict mode ($p_w > p_v$ for all $v \neq a_w$), Hoeffding's inequality gives $\mathbb{P}(v_1 = a_w) \ge 1 - M \exp(-c G) \to 1$ for $c = \tfrac{1}{2}(p_w - \max_{v\neq a_w} p_v)^2 > 0$. On the event $\{v_1 = a_w\}$ with $0 < N_w < G$, majority-vote rewards assign $r_i^{\text{maj}} = 0$ to every correct rollout ($\hat{a}_i = a_{\text{gold}}$) and $\bar{r}^{\text{maj}} = N_w/G > 0$, yielding $\hat{A}_i = -\bar{r}^{\text{maj}}/\sigma_r < 0$. Moreover, $\mathbb{P}(k_{\text{gold}} = 0) = (1-q)^G$; when $k_{\text{gold}} = 0$, oracle outcome rewards satisfy $r_1 = \dots = r_G = 0$, so $\hat{A}_i \equiv 0$ and the policy gradient vanishes identically.

\emph{Part (ii):} Under a blind auditor returning $a^\star$ with $\mathbb{P}(a^\star = a_{\text{gold}}) = \alpha > \tfrac{1}{2}$, any rollout with $\hat{a}_i = a_{\text{gold}}$ receives $\mathbb{E}[r_i \mid \hat{a}_i = a_{\text{gold}}] = \alpha$, whereas any rollout with $\hat{a}_i \neq a_{\text{gold}}$ satisfies $\mathbb{E}[r_i \mid \hat{a}_i \neq a_{\text{gold}}] = \mathbb{P}(a^\star = \hat{a}_i) \le 1 - \alpha$. Subtracting the two gives $\mathbb{E}[r_i \mid \hat{a}_i = a_{\text{gold}}] - \mathbb{E}[r_i \mid \hat{a}_i \neq a_{\text{gold}}] \ge 2\alpha - 1 > 0$, so group-centered advantages assign positive expected credit whenever $0 < k < G$. Finally, when $k = 0$ and Clean-Solution Gate $\mathcal{G}(y^\star, a^\star)$ injects one verified trace ($r_{i_{\text{rep}}} = 1$, remaining $G-1$ slots $r_i = 0$), the group mean is $\bar{r} = 1/G$ and $\mathrm{Var}(r) = \frac{1}{G}(1 - \frac{1}{G})^2 + \frac{G-1}{G}(\frac{1}{G})^2 = \frac{G-1}{G^2} > 0$, guaranteeing a non-zero update direction.
\end{proof}

\subsection{Notation summary}
Table~\ref{tab:notation} summarizes all mathematical symbols used in Section~\ref{sec:method} and Algorithm~\ref{alg:c2w}.

\begin{table}[htbp]
\centering
\caption{\textbf{Summary of notation} used throughout Section~\ref{sec:method} and Algorithm~\ref{alg:c2w}.}
\label{tab:notation}
\vspace{2pt}
\renewcommand{\arraystretch}{1.10}
\resizebox{\textwidth}{!}{%
\begin{tabular}{l|l||l|l}
\wefttop
\textbf{Symbol} & \textbf{Definition} & \textbf{Symbol} & \textbf{Definition} \\
\hline
$\pi_\theta,\, \pi_{\theta_{\text{old}}}$ & Active policy and synchronized rollout snapshot & $z^\star,\, y^\star,\, a^\star$ & Auditor thinking trace, post-\texttt{</think>} solution, answer \\
$\mathcal{D},\, x_b$ & Unlabeled prompt distribution and $b$-th prompt ($b{\le}B$) & $\mathcal{G}(y^\star, a^\star)$ & Clean-Solution Gate for Self-LUFFY hygiene \\
$G,\, y_{b,i},\, \hat{a}_{b,i}$ & Group size ($8$), $i$-th fast rollout, extracted answer & $r_{b,i},\, k_b,\, k_{\max}$ & Verification reward $\in\{0,1\}$, verified count, rescue cap \\
$\mathcal{C}_b{=}\{(v_j,\mathcal{I}_j)\}_{j=1}^M$ & Symbolic answer clusters (value $v_j$, indices $\mathcal{I}_j$) & $m_{b,i},\, i_{\text{rep}}$ & Off-policy rescue indicator $\in\{0,1\}$, replaced slot \\
$\tilde{y}_j,\, \sigma,\, \tilde{\mathcal{R}}_b$ & Shortest cluster rep, random permutation, shuffled list & $\hat{A}_{b,i},\, A_{b,i},\, B_{\text{act}}$ & Group advantage, scaled advantage, active groups \\
$L_{\max},\, \mu$ & Fast max length ($4{,}096$), PPO inner epochs ($2$) & $\rho_{b,i,t},\, p_{b,i,t},\, \gamma$ & Token ratio, stop-grad prob $\mathrm{sg}(\pi_\theta)$, LUFFY $\gamma{=}0.1$ \\
$\epsilon_{\text{low}},\, \epsilon_{\text{high}},\, \beta$ & DAPO clip bounds ($0.20, 0.28$), KL weight ($0.0$) & $r_{\text{LoRA}},\, \alpha_{\text{LoRA}}$ & LoRA rank ($64$) and scaling factor ($128$) \\
\weftbot
\end{tabular}}
\end{table}

\section{Training Hyperparameters, Compute Cost, and Sensitivity}
\label{app:hyperparams}

Table~\ref{tab:hyperparams} lists exact training hyperparameters and measured wall-clock GPU-hours across all methods in Table~\ref{tab:main}; every run shares identical base checkpoints, unlabeled prompt ordering, evaluation harness, and LoRA configuration ($r_{\text{LoRA}}{=}64, \alpha_{\text{LoRA}}{=}128$, dropout $0.05$, targeting \texttt{q/k/v/o/gate/up/down\_proj} in \texttt{bf16} with FlashAttention-2).

\begin{table}[htbp]
\centering
\caption{\textbf{Exact training hyperparameters and measured wall-clock compute cost (GPU-hours)} recorded automatically in our run manifest. Because \textsc{C2W} skips $44$--$48\%$ unanimous prompts, its total wall-clock GPU-hours on \texttt{Qwen3-8B} ($17.01$h) remain within $+16.8\%$ of \texttt{TTRL} ($14.55$h) and \emph{below} \texttt{Intuitor} ($17.57$h) and \texttt{RENT} ($17.68$h).}
\label{tab:hyperparams}
\vspace{2pt}
\renewcommand{\arraystretch}{1.12}
\resizebox{\textwidth}{!}{%
\begin{tabular}{l|c|cccc|cc}
\wefttop
\textbf{Method} & \textbf{GT / Test?} & \textbf{Loss / Objective} & \textbf{LR (Sched.)} & \textbf{KL $\beta$} & \textbf{Batch ($G$)} & \textbf{4B GPU-h $\downarrow$} & \textbf{8B GPU-h $\downarrow$} \\
\hline
Supervised SFT (GT) & Yes (GT) & Cross-Entropy & $2{\times}10^{-5}$ (cos) & --- & 16 (1) & 0.42 & --- \\
Offline Self-Think SFT & No & Self-Think CE & $2{\times}10^{-5}$ (cos) & --- & 16 (1) & 1.54 & 2.54 \\
OPSD~\citep{zhao2026opsd} & Yes (GT) & Forward KL (clip=0) & $2{\times}10^{-5}$ (cos) & --- & 16 (1) & 2.25 & 11.43 \\
$\text{OP}^2\text{SD}$~\citep{ichihara2026op2sd} & No & Forward KL (clip=0) & $2{\times}10^{-5}$ (cos) & --- & 16 (1) & 2.25 & 11.01 \\
\hline
RENT~\citep{prabhudesai2025rent} & No & GRPO (neg.\ entropy) & $5{\times}10^{-6}$ (const) & 0.0 & 16 (8) & 23.47 & 17.68 \\
Intuitor~\citep{zhao2026intuitor} & No & GRPO (self-certainty) & $5{\times}10^{-6}$ (const) & 0.0 & 16 (8) & 21.34 & 17.57 \\
TTRL~\citep{zuo2025ttrl} & No & GRPO (majority vote) & $5{\times}10^{-6}$ (const) & 0.0 & 16 (8) & 19.03 & \textcolor{weftred}{\textbf{14.55}} \\
GRPO-GT (Oracle) & Yes (GT) & GRPO (exact match) & $5{\times}10^{-6}$ (const) & 0.0 & 16 (8) & 20.34 & \textcolor{weftgreen}{\textbf{14.66}} \\
\hline
\textsc{C2W}-GRPO (Ablation) & No & GRPO + LUFFY ($k_{\max}{=}1$) & $1.2{\times}10^{-5}$ (cos) & 0.0 & 16 (8) & \textcolor{weftred}{\textbf{8.93}} & 17.81 \\
\hline
\textbf{\textsc{C2W} (Ours)} & \textbf{No} & \textbf{DAPO + LUFFY ($k_{\max}{=}3$)} & \textbf{$3/2{\times}10^{-5}$ (cos)} & \textbf{0.0} & \textbf{32/16 (8)} & \textcolor{weftgreen}{\textbf{14.71$^\star$}} & \textcolor{weftblue}{\textbf{17.01}} \\
\weftbot
\end{tabular}}\par\vspace{3.5pt}
{\scriptsize $^\star$Measured at 100 steps under identical 2-GPU timing ($29.42$ GPU-h for the full 200-step diagnostic run; 8B runs are all 100 steps; RL top-3 fastest highlighted in \textcolor{weftred}{\textbf{red}}, \textcolor{weftgreen}{\textbf{green}}, \textcolor{weftblue}{\textbf{blue}}). All methods use identical LoRA ($r_{\text{LoRA}}{=}64, \alpha_{\text{LoRA}}{=}128$, dropout $0.05$, all 7 attention+MLP projections, \texttt{bf16}). 4B \textsc{C2W} uses batch 32 ($\text{lr}{=}3{\times}10^{-5}$) and 8B uses batch 16 ($\text{lr}{=}2{\times}10^{-5}$, matching $\sqrt{\text{batch}}$ scaling).}
\end{table}

\paragraph{Optimizer invariance and step-horizon sensitivity.}
To keep Tables~\ref{tab:main}--\ref{tab:think16k} free of multi-checkpoint clutter, each main table reports a single fixed canonical \textsc{C2W} checkpoint per regime. Table~\ref{tab:sensitivity} reports the full grid across optimizer variants (\textsc{C2W}-GRPO with sequence-mean GRPO and $k_{\max}{=}1$ vs.\ \textsc{C2W} with DAPO Clip-Higher and $k_{\max}{=}3$) and step horizons across \texttt{4B/8B} Non-Think, \texttt{8B} 16k Thinking, and \texttt{4B/8B} \texttt{KodCode-10K}. Vanilla \textsc{C2W}-GRPO already outperforms Oracle \texttt{GRPO-GT} on both 4B ($44.71$ vs.\ $43.74$) and 8B ($45.39$ vs.\ $44.37$), while \textsc{C2W} stays ahead of every baseline across steps 50--100, reaching 67.84 \texttt{HE+} and 66.47 \texttt{MBPP+} on 4B at step 100, 78.05 \texttt{HE+} ($+8.23$) on 8B 16k Thinking at step 75, and 80.34 \texttt{HE+} ($+3.05$) on 8B \texttt{KodCode-10K} at step 75.

\begin{table}[htbp]
\centering
\caption{\textbf{Optimizer invariance (\textsc{C2W}-GRPO vs.\ \textsc{C2W}) and checkpoint step-horizon sensitivity across regimes (\texttt{4B/8B} Non-Think, \texttt{8B} 16k Thinking, and \texttt{4B/8B} \texttt{KodCode-10K}).} All main comparison tables report a single fixed canonical checkpoint (bolded rows); best Math 5-Avg (or Code \texttt{HE+} on \texttt{KodCode-10K}) per regime in \textcolor{weftred}{\textbf{red}}. Vanilla GRPO (\textsc{C2W}-GRPO) already surpasses Oracle \texttt{GRPO-GT} on both 4B ($44.71\%$ vs.\ $43.74\%$) and 8B ($45.39\%$ vs.\ $44.37\%$).}
\label{tab:sensitivity}
\vspace{2pt}
\renewcommand{\arraystretch}{1.12}
\resizebox{\textwidth}{!}{%
\begin{tabular}{l|l|ccccc|c|ccc}
\wefttop
\textbf{Regime} & \textbf{Variant / Checkpoint} & \textbf{AIME24 $\uparrow$} & \textbf{AIME25 $\uparrow$} & \textbf{HMMT25 $\uparrow$} & \textbf{MATH500 $\uparrow$} & \textbf{AMC23 $\uparrow$} & \textbf{Math Avg $\uparrow$} & \textbf{HE+ $\uparrow$} & \textbf{MBPP+ $\uparrow$} & \textbf{GPQA $\uparrow$} \\
\hline
4B Non-Think & Vanilla GRPO ($k_{\max}{=}1$): \textsc{C2W}-GRPO & 27.50 & 23.61 & 12.50 & 86.80 & 73.12 & 44.71 & 63.41 & 66.07 & 46.59 \\
4B Non-Think & Vanilla GRPO ($k_{\max}{=}3$): step 100 & 27.78 & 23.89 & 13.06 & 85.80 & 73.12 & 44.73 & 64.18 & 65.41 & --- \\
4B Non-Think & DAPO ($k_{\max}{=}3$): step 25 & 24.17 & 24.72 & 13.33 & 85.45 & 68.75 & 43.28 & 63.57 & 62.50 & --- \\
4B Non-Think & DAPO ($k_{\max}{=}3$): step 50 & 29.72 & 25.28 & 13.06 & 86.95 & 73.12 & 45.63 & 66.01 & 62.96 & --- \\
4B Non-Think & \textbf{DAPO ($k_{\max}{=}3$): step 75 (Canonical)} & 29.44 & 24.17 & 15.00 & 86.90 & 74.38 & \textcolor{weftred}{\textbf{45.98}} & 67.38 & 64.95 & 46.34 \\
4B Non-Think & DAPO ($k_{\max}{=}3$): step 100 & 29.44 & 24.72 & 15.28 & 86.75 & 71.88 & 45.61 & \textcolor{weftred}{\textbf{67.84}} & \textcolor{weftred}{\textbf{66.47}} & --- \\
\hline
8B Non-Think & Vanilla GRPO ($k_{\max}{=}1$): \textsc{C2W}-GRPO & 33.33 & 21.67 & 11.94 & 85.65 & 74.38 & 45.39 & 68.90 & 71.76 & 48.61 \\
8B Non-Think & \textbf{DAPO ($k_{\max}{=}3$): step 75 (Canonical)} & 31.94 & 24.72 & 13.33 & 86.10 & 76.88 & \textcolor{weftred}{\textbf{46.59}} & \textcolor{weftred}{\textbf{69.66}} & 71.23 & \textcolor{weftred}{\textbf{50.51}} \\
8B Non-Think & DAPO ($k_{\max}{=}3$): step 100 & 32.22 & 22.22 & 14.44 & 87.35 & 73.12 & 45.87 & \textcolor{weftred}{\textbf{69.66}} & 71.10 & --- \\
\hline
8B Think 16k & \textbf{DAPO ($k_{\max}{=}3$): step 50 (Canonical)} & 66.67 & 55.28 & 35.56 & 94.80 & 93.12 & \textcolor{weftred}{\textbf{69.09}} & 76.52 & 73.41 & --- \\
8B Think 16k & DAPO ($k_{\max}{=}3$): step 75 & 64.44 & 54.44 & 39.44 & 94.65 & 88.75 & 68.34 & \textcolor{weftred}{\textbf{78.05}} & \textcolor{weftred}{\textbf{74.27}} & --- \\
\hline
4B KodCode & w/o Code Self-LUFFY (Ablation) & 21.94 & 20.28 & 10.00 & 84.25 & 67.50 & 40.79 & 64.48 & 64.75 & --- \\
4B KodCode & Code Self-LUFFY: step 50 & 23.89 & 20.83 & 10.28 & 83.85 & 65.00 & 40.77 & \textcolor{weftred}{\textbf{65.40}} & 65.34 & --- \\
4B KodCode & \textbf{Code Self-LUFFY: step 75 (Canonical)} & 26.39 & 22.22 & 13.89 & 84.80 & 70.00 & \textcolor{weftred}{\textbf{43.46}} & 64.33 & \textcolor{weftred}{\textbf{66.27}} & --- \\
\hline
8B KodCode$^\ddagger$ & \textbf{Code Self-LUFFY: step 50 (Canonical)} & 28.33 & 21.94 & 12.78 & 84.45 & 71.88 & \textcolor{weftred}{\textbf{43.88}} & 80.03 & \textcolor{weftred}{\textbf{72.42}} & --- \\
8B KodCode$^\ddagger$ & Code Self-LUFFY: step 75 & 26.67 & 21.39 & 12.50 & 84.70 & 67.50 & 42.55 & \textcolor{weftred}{\textbf{80.34}} & 72.16 & --- \\
\weftbot
\end{tabular}}
\end{table}
\FloatBarrier

\section{Mechanism Diagnostics, Telemetry, and Per-Split Breakdowns}
\label{app:details}

\begin{figure}[htbp]
\centering
{\phantomsubcaption\label{fig:sep_mw}}{\phantomsubcaption\label{fig:dyn_budget}}{\phantomsubcaption\label{fig:pass12_bars}}
\includegraphics[width=\textwidth]{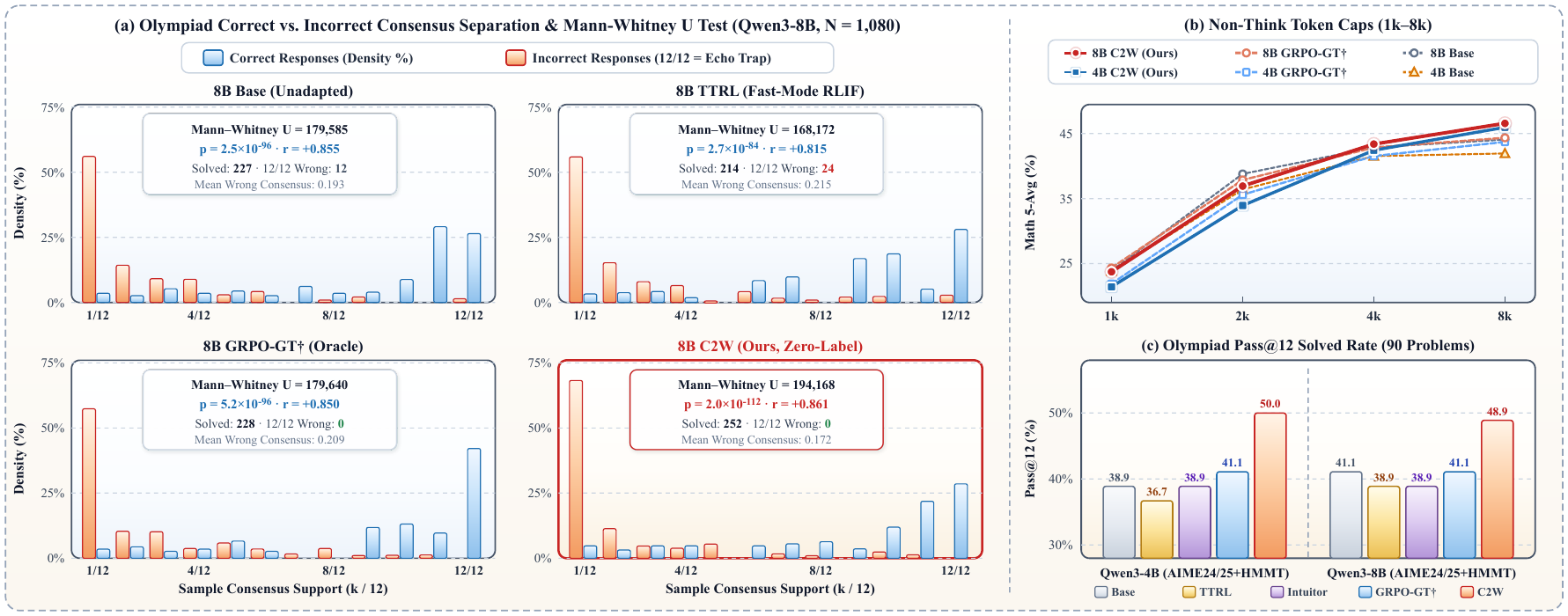}
\vspace{-1pt}
\caption{\textbf{Olympiad consensus separation, Non-Think token-budget scaling, and \texttt{Pass@12} solved counts.} \textbf{(a)} Sample consensus density ($k/12$) for correct (blue) vs.\ incorrect (coral) responses across 90 Olympiad problems (\texttt{AIME24/25+HMMT25}, $N{=}1{,}080$ responses per \texttt{Qwen3-8B} checkpoint). Majority-voting \textsc{TTRL} doubles $12/12$ unanimous-wrong traps ($12{\to}24$, $r{=}0.815$), whereas \textsc{C2W} eliminates all $12/12$ wrong traps ($0$), reaches the lowest wrong consensus ($0.172$), and achieves the sharpest Mann--Whitney U separation ($U{=}194{,}168,\, p{=}2.0{\times}10^{-112},\, r{=}0.861$). \textbf{(b)} Across $1\text{k}$--$8\text{k}$ Non-Think caps, \textsc{C2W} leads Base and Oracle \texttt{GRPO-GT} at 4k and 8k on both scales. \textbf{(c)} Olympiad \texttt{Pass@12} rises from 38.9\% to 50.0\% ($45/90$) on 4B and from 41.1\% to 48.9\% ($44/90$) on 8B.}
\label{fig:separation_mw}
\end{figure}

\begin{figure}[htbp]
\centering
\includegraphics[width=\textwidth]{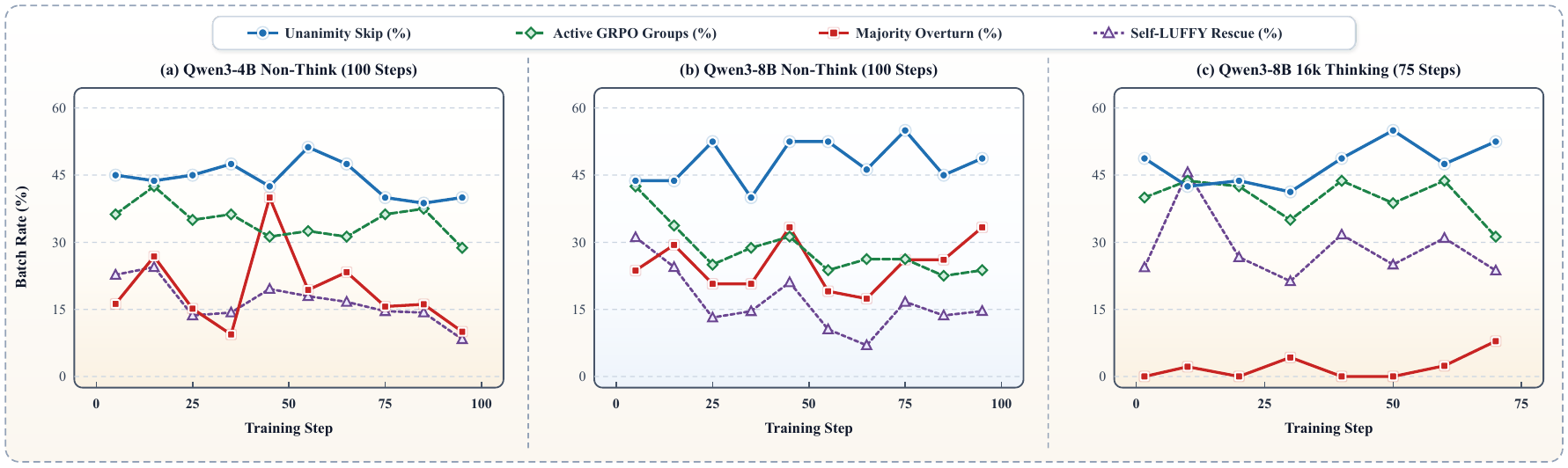}
\vspace{-1pt}
\caption{\textbf{Live online training telemetry across three \textsc{C2W} regimes: \texttt{Qwen3-4B} Non-Think, \texttt{Qwen3-8B} Non-Think, and \texttt{Qwen3-8B} 16k Thinking Mode} (aggregated bins from online training logs). Across all three regimes, unanimity skipping bypasses $44.1\%$--$48.8\%$ of already-mastered prompts while Same-Weight Self-LUFFY rescue ($16.8\%$--$28.9\%$) and active GRPO groups remain stationary without signal collapse.}
\label{fig:telemetry}
\end{figure}

\begin{figure}[htbp]
\centering
\includegraphics[width=\textwidth]{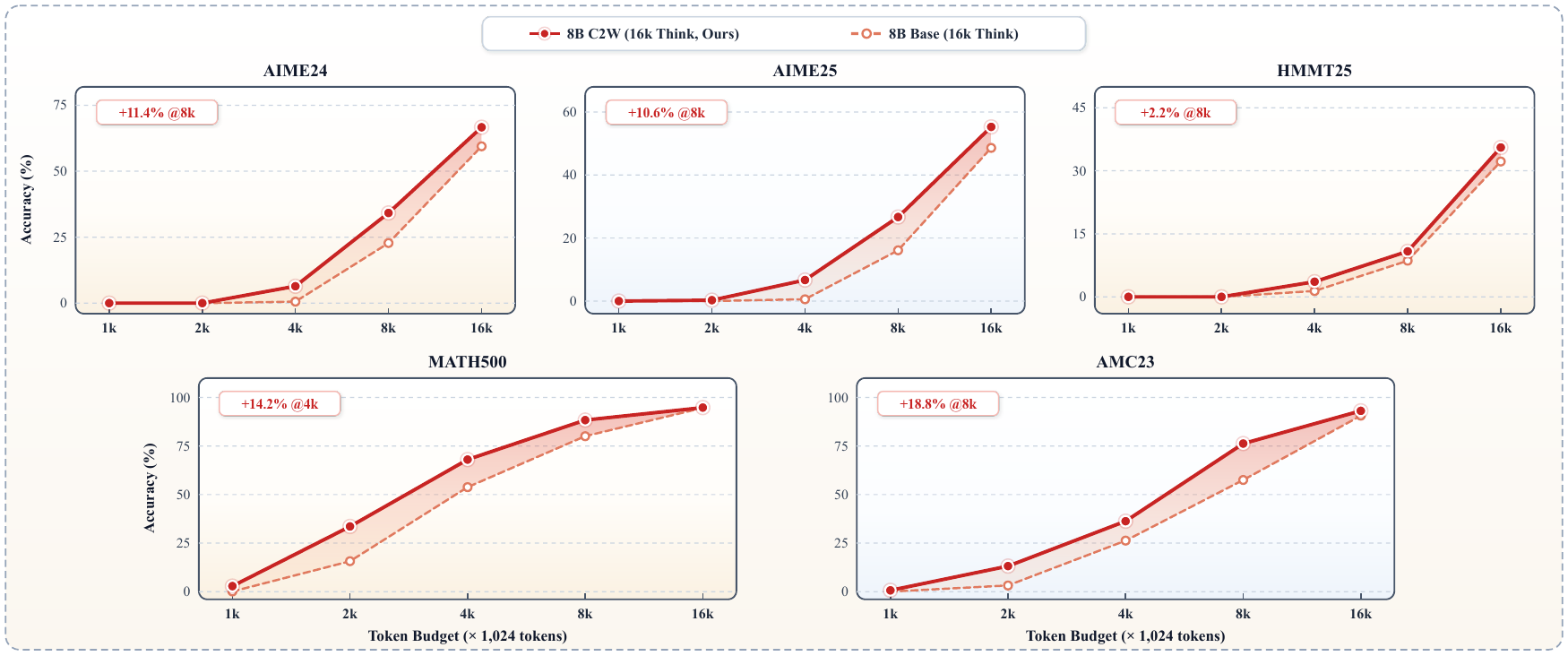}
\vspace{-1pt}
\caption{\textbf{Per-benchmark 16k Thinking-Mode token-budget scaling curves across all 5 math competitions} (\texttt{AIME24}, \texttt{AIME25}, \texttt{HMMT25}, \texttt{MATH500}, \texttt{AMC23}; $1\text{k}$--$16\text{k}$ caps). Shaded coral ribbons highlight consistent \textsc{C2W} gains on every single competition—lifting 8k accuracy by $+18.75\%$ on \texttt{AMC23} ($57.50\%{\to}76.25\%$), $+11.39\%$ on \texttt{AIME24} ($22.78\%{\to}34.17\%$), $+10.56\%$ on \texttt{AIME25} ($16.11\%{\to}26.67\%$), and 4k accuracy by $+14.20\%$ on \texttt{MATH500} ($53.80\%{\to}68.00\%$).}
\label{fig:per_bench_budget}
\end{figure}

\begin{figure}[htbp]
\centering
\includegraphics[width=\textwidth]{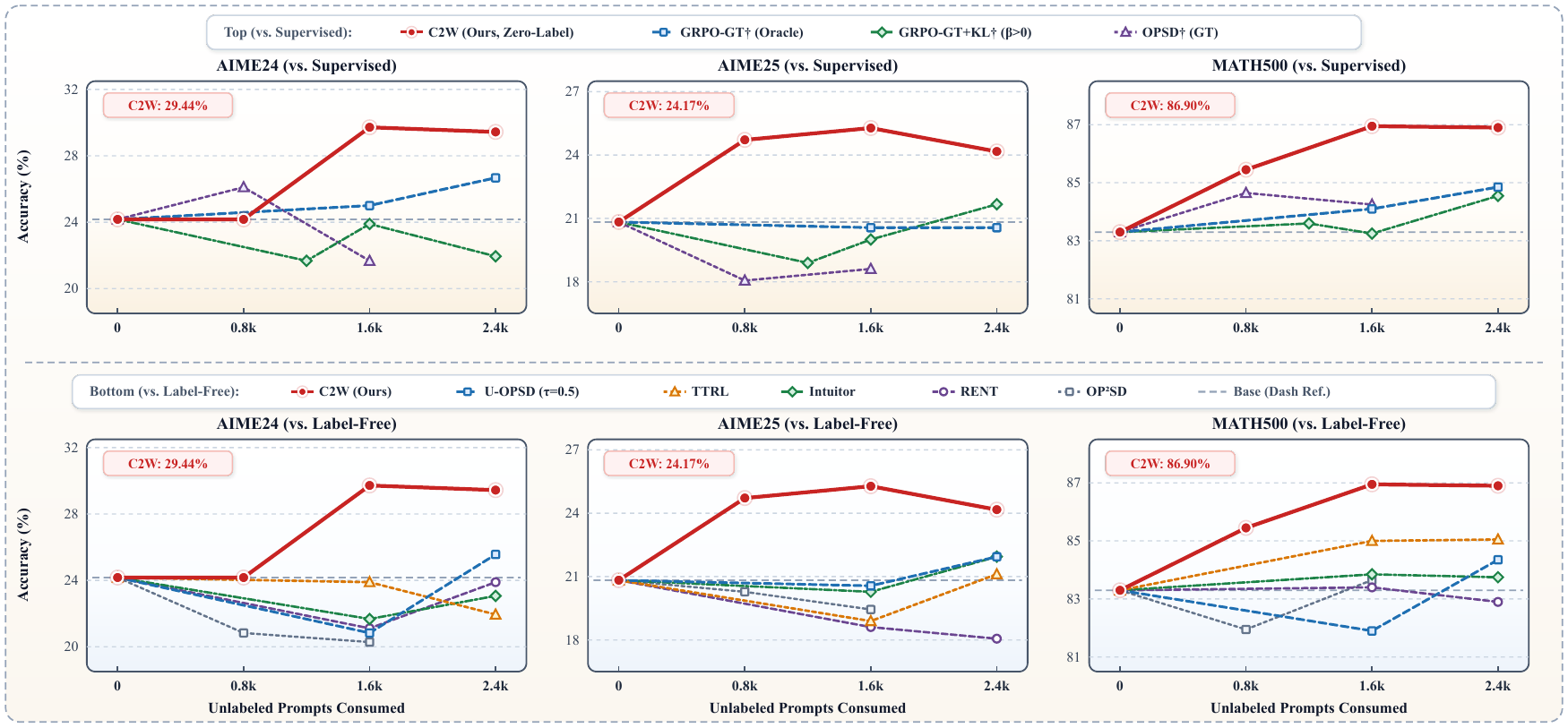}
\vspace{-1pt}
\caption{\textbf{Per-benchmark training curves on \texttt{Qwen3-4B} Non-Think across \texttt{AIME24}, \texttt{AIME25}, and \texttt{MATH500}} plotted against unlabeled prompts consumed ($0$--$2{,}400$, matching our canonical Table~\ref{tab:main} budget). \textbf{Top:} Zero-label \textsc{C2W} against supervised baselines (\texttt{GRPO-GT}$^\dagger$, \texttt{GRPO-GT+KL}$^\dagger$, and \textsc{OPSD}$^\dagger$). \textbf{Bottom:} \textsc{C2W} against label-free baselines—including \textsc{U-OPSD} ($\tau{=}0.5$, 43.87 Math 5-Avg at 2.4k prompts)~\citep{li2026uopsd}, \textsc{TTRL}, \textsc{Intuitor}, \textsc{RENT}, and $\text{OP}^2\text{SD}$. \textsc{C2W} pulls ahead on all three benchmarks by 1.6k prompts and remains highest through 2.4k prompts.}
\label{fig:train_curves_grid}
\end{figure}

\begin{figure}[htbp]
\centering
\includegraphics[width=\textwidth]{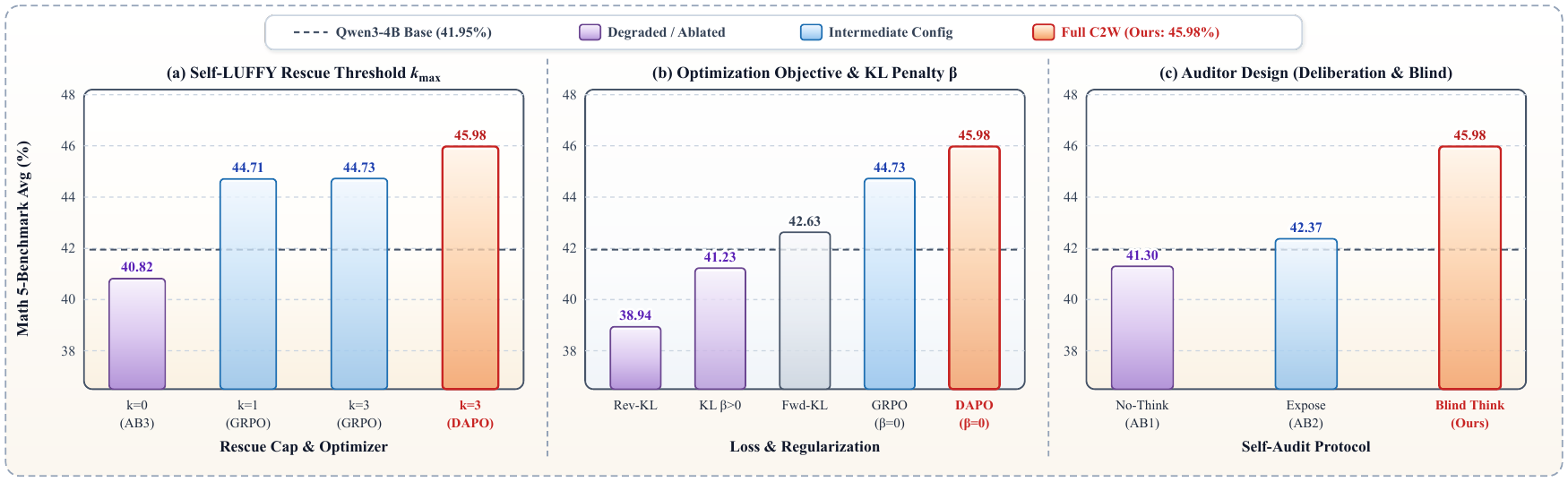}
\vspace{-1pt}
\caption{\textbf{Configuration ablations on \texttt{Qwen3-4B} Non-Think (vertical axis: Math 5-Avg \%; dashed line: Base 41.95\%).} \textbf{(a)} Self-LUFFY rescue threshold $k_{\max}$: removing rescue ($k_{\max}{=}0$) falls below Base (40.82), whereas $k_{\max}{=}1, 3$ climbs to 44.71--44.73 under GRPO and 45.98 with DAPO. \textbf{(b)} Objective and KL regularization $\beta$: token-level reverse/forward KL and KL-penalized RL ($\beta{>}0$) trail KL-free GRPO and DAPO by 3.35--7.04 points. \textbf{(c)} Auditor design: fast non-thinking judging (\texttt{AB1}) and vote-exposed auditing (\texttt{AB2}) lose 4.68 and 3.61 points relative to blind deliberative auditing.}
\label{fig:config_ablations}
\end{figure}

Table~\ref{tab:diag_probe} gives the complete 300-prompt verification audit diagnostic across \texttt{Qwen3-4B} and \texttt{Qwen3-8B} analyzed in Sections~\ref{sec:direct_verif} and~\ref{sec:probe}. On both scales, $8/8$-unanimous fast rollouts ($119$ and $129$ of $300$ prompts) achieve 97.5\% and 96.9\% ground-truth accuracy, confirming that skipping unanimous prompts loses virtually no signal, while \textsc{C2W} blind thinking audit ranks first on overall accuracy, majority-wrong recoveries, and zero-support ($k{=}0$) solves. Figure~\ref{fig:separation_mw} measures correct-vs-incorrect sample consensus separation across 90 Olympiad problems ($N{=}1{,}080$ responses per 8B model) via Mann--Whitney U tests alongside Non-Think token-budget curves and \texttt{Pass@12} solved frontiers. Figure~\ref{fig:telemetry} plots binned online telemetry across \texttt{4B/8B} Non-Think and \texttt{8B} 16k Thinking, confirming stationary unanimity skipping and Self-LUFFY rescue without collapse, and Figure~\ref{fig:per_bench_budget} reports per-competition 16k Thinking token-budget curves across all five math contests. Tables~\ref{tab:budget_detail} and~\ref{tab:gpqa_full} report full \texttt{Avg@N}/\texttt{Maj@N}/\texttt{Pass@N} aggregation, per-contest \texttt{Pass@12}, token-cap accuracy, and three-discipline \texttt{GPQA-Diamond} breakdowns. Finally, Figure~\ref{fig:train_curves_grid} plots per-benchmark \texttt{Qwen3-4B} training trajectories on \texttt{AIME24}, \texttt{AIME25}, and \texttt{MATH500} against supervised and label-free baselines (including \textsc{U-OPSD}~\citep{li2026uopsd}), and Figure~\ref{fig:config_ablations} summarizes three-axis configuration ablations over rescue cap $k_{\max}$, objective/KL penalty $\beta$, and auditor design.

\begin{table}[htbp]
\centering
\caption{\textbf{Multi-scale 300-prompt verification audit diagnostic} across frozen \texttt{Qwen3-4B} and \texttt{Qwen3-8B} on held-out \texttt{OpenThoughts-30k} ($G{=}8$ Non-Think rollouts per prompt; $8/8$-unanimous prompts reach 96.9\%--97.5\% accuracy and are skipped; top three per scale in \textcolor{weftred}{\textbf{red}}, \textcolor{weftgreen}{\textbf{green}}, \textcolor{weftblue}{\textbf{blue}}). Blind deliberative auditing (\textsc{C2W}) ranks first on overall accuracy, majority-wrong recoveries, and zero-support ($k{=}0$) solves on both scales ($+9.59$ and $+11.08$ points over majority voting).}
\label{tab:diag_probe}
\vspace{2pt}
\renewcommand{\arraystretch}{1.10}
\resizebox{\textwidth}{!}{%
\begin{tabular}{l|l|ccc|cc|cc}
\wefttop
\textbf{Scale} & \textbf{Judge / Verifier} & \textbf{Fin.\%} & \textbf{Non-Unan $\uparrow$} & \textbf{Overall $\uparrow$} & \textbf{Maj-Wrong Recov. $\uparrow$} & \textbf{Zero-Supp. Solve $\uparrow$} & \textbf{Flip Prec. $\uparrow$} & \textbf{Harm $\downarrow$} \\
\hline
\multirow{4}{*}{\textbf{Qwen3-4B}} & MajVote (TTRL) & 100.0 & \textcolor{weftblue}{\textbf{67.96}} & \textcolor{weftblue}{\textbf{79.67}} & 0.0 (0/58) & 0.0 (0/29) & --- & 0 \\
& AB1 (No-Think Judge) & 97.8 & 63.84 & 77.36 & \textcolor{weftgreen}{\textbf{22.4}} (13/58) & \textcolor{weftred}{\textbf{3.5}} (1/29) & 25.5 & 20 \\
& AB2 (Expose Majority) & 81.8 & \textcolor{weftgreen}{\textbf{81.08}} & \textcolor{weftgreen}{\textbf{88.39}} & \textcolor{weftblue}{\textbf{20.7}} (12/58) & \textcolor{weftgreen}{\textbf{0.0}} (0/29) & 68.8 & 0 \\
& \textbf{\textsc{C2W} (Blind Think)} & 83.4 & \textcolor{weftred}{\textbf{82.78}} & \textcolor{weftred}{\textbf{89.26}} & \textcolor{weftred}{\textbf{29.3}} (17/58) & \textcolor{weftred}{\textbf{3.5}} (1/29) & 59.3 & 2 \\
\hline
\multirow{4}{*}{\textbf{Qwen3-8B}} & MajVote (TTRL) & 100.0 & \textcolor{weftblue}{\textbf{63.74}} & \textcolor{weftblue}{\textbf{78.00}} & 0.0 (0/62) & 0.0 (0/31) & --- & 0 \\
& AB1 (No-Think Judge) & 98.2 & 56.55 & 74.07 & \textcolor{weftblue}{\textbf{19.4}} (12/62) & \textcolor{weftblue}{\textbf{0.0}} (0/31) & 23.1 & 24 \\
& AB2 (Expose Majority) & 77.8 & \textcolor{weftred}{\textbf{81.20}} & \textcolor{weftgreen}{\textbf{88.93}} & \textcolor{weftgreen}{\textbf{30.6}} (19/62) & \textcolor{weftgreen}{\textbf{12.9}} (4/31) & 70.4 & 3 \\
& \textbf{\textsc{C2W} (Blind Think)} & 63.7 & \textcolor{weftgreen}{\textbf{79.82}} & \textcolor{weftred}{\textbf{89.08}} & \textcolor{weftred}{\textbf{33.9}} (21/62) & \textcolor{weftred}{\textbf{22.6}} (7/31) & 75.0 & 4 \\
\weftbot
\end{tabular}}
\end{table}
\begin{table}[htbp]
\centering
\caption{\textbf{Test-time aggregation (\texttt{Maj@N}, \texttt{Pass@N}), per-contest \texttt{Pass@12} (\texttt{AIME24/25}, \texttt{HMMT25}), token-budget accuracy (\texttt{Acc@1k/4k/8k}), and mean length} (top three per scale in \textcolor{weftred}{\textbf{red}}, \textcolor{weftgreen}{\textbf{green}}, \textcolor{weftblue}{\textbf{blue}}). \textsc{C2W} expands \texttt{Pass@12} by $+10.0$--$13.4\%$ on hard Olympiads while beating \texttt{Base}, \texttt{TTRL}, and Oracle \texttt{GRPO-GT} at $4\text{k}$ and $8\text{k}$ token budgets.}
\label{tab:budget_detail}
\vspace{2pt}
\renewcommand{\arraystretch}{1.10}
\resizebox{\textwidth}{!}{%
\begin{tabular}{l|ccc|ccc|cccc}
\wefttop
\textbf{Model} & \textbf{Avg@N $\uparrow$} & \textbf{Maj@N $\uparrow$} & \textbf{Pass@N $\uparrow$} & \textbf{A24 P@12 $\uparrow$} & \textbf{A25 P@12 $\uparrow$} & \textbf{H25 P@12 $\uparrow$} & \textbf{Acc@1k $\uparrow$} & \textbf{Acc@4k $\uparrow$} & \textbf{Acc@8k $\uparrow$} & \textbf{Mean Tok} \\
\hline
4B Base & 41.95 & 45.27 & \textcolor{weftblue}{\textbf{59.19}} & \textcolor{weftgreen}{\textbf{50.0}} & 43.3 & \textcolor{weftblue}{\textbf{23.3}} & \textcolor{weftgreen}{\textbf{23.82}} & \textcolor{weftblue}{\textbf{41.56}} & 41.95 & 2354 \\
4B TTRL & \textcolor{weftblue}{\textbf{42.06}} & \textcolor{weftblue}{\textbf{50.18}} & 57.90 & \textcolor{weftblue}{\textbf{40.0}} & \textcolor{weftgreen}{\textbf{50.0}} & 20.0 & \textcolor{weftred}{\textbf{24.51}} & 40.79 & \textcolor{weftblue}{\textbf{42.06}} & 2468 \\
4B GRPO-GT$^\dagger$ & \textcolor{weftgreen}{\textbf{43.74}} & \textcolor{weftgreen}{\textbf{50.51}} & \textcolor{weftgreen}{\textbf{61.73}} & \textcolor{weftgreen}{\textbf{50.0}} & \textcolor{weftblue}{\textbf{46.7}} & \textcolor{weftgreen}{\textbf{26.7}} & \textcolor{weftblue}{\textbf{21.87}} & \textcolor{weftgreen}{\textbf{41.56}} & \textcolor{weftgreen}{\textbf{43.74}} & 3141 \\
\textbf{4B \textsc{C2W} (Ours)} & \textcolor{weftred}{\textbf{45.98}} & \textcolor{weftred}{\textbf{52.49}} & \textcolor{weftred}{\textbf{66.46}} & \textcolor{weftred}{\textbf{60.0}} & \textcolor{weftred}{\textbf{53.3}} & \textcolor{weftred}{\textbf{36.7}} & 21.41 & \textcolor{weftred}{\textbf{42.45}} & \textcolor{weftred}{\textbf{45.98}} & 3283 \\
\hline
8B Base & \textcolor{weftblue}{\textbf{44.10}} & \textcolor{weftgreen}{\textbf{51.23}} & \textcolor{weftblue}{\textbf{61.35}} & \textcolor{weftgreen}{\textbf{53.3}} & \textcolor{weftgreen}{\textbf{46.7}} & \textcolor{weftgreen}{\textbf{23.3}} & \textcolor{weftblue}{\textbf{23.89}} & \textcolor{weftgreen}{\textbf{42.90}} & \textcolor{weftblue}{\textbf{44.10}} & 2378 \\
8B TTRL & 42.75 & 47.77 & 58.67 & \textcolor{weftgreen}{\textbf{53.3}} & \textcolor{weftblue}{\textbf{40.0}} & \textcolor{weftgreen}{\textbf{23.3}} & \textcolor{weftgreen}{\textbf{24.15}} & 41.88 & 42.75 & 2343 \\
8B GRPO-GT$^\dagger$ & \textcolor{weftgreen}{\textbf{44.37}} & \textcolor{weftblue}{\textbf{50.63}} & \textcolor{weftgreen}{\textbf{61.55}} & \textcolor{weftblue}{\textbf{50.0}} & \textcolor{weftblue}{\textbf{40.0}} & \textcolor{weftred}{\textbf{33.3}} & \textcolor{weftred}{\textbf{24.33}} & \textcolor{weftblue}{\textbf{42.86}} & \textcolor{weftgreen}{\textbf{44.37}} & 2450 \\
\textbf{8B \textsc{C2W} (Ours)} & \textcolor{weftred}{\textbf{46.59}} & \textcolor{weftred}{\textbf{56.21}} & \textcolor{weftred}{\textbf{67.17}} & \textcolor{weftred}{\textbf{60.0}} & \textcolor{weftred}{\textbf{53.3}} & \textcolor{weftred}{\textbf{33.3}} & 23.73 & \textcolor{weftred}{\textbf{43.40}} & \textcolor{weftred}{\textbf{46.59}} & 3244 \\
\weftbot
\end{tabular}}
\end{table}
\begin{table}[!t]
\centering
\caption{\textbf{Full per-discipline \texttt{GPQA-Diamond} breakdown} (198 questions: 86 Physics, 93 Chemistry, 19 Biology; \texttt{val\_n}$=4$, Non-Think mode; top three per scale in \textcolor{weftred}{\textbf{red}}, \textcolor{weftgreen}{\textbf{green}}, \textcolor{weftblue}{\textbf{blue}}). On 4-choice MCQ, random guessing yields $68.4\%$ \texttt{Pass@4} and each Biology question represents $5.26\%$, making \texttt{Avg@4} and quantitative \texttt{Physics} (Main Table~\ref{tab:gpqa}) the most reliable transfer indicators.}
\label{tab:gpqa_full}
\vspace{2pt}
\renewcommand{\arraystretch}{1.10}
\resizebox{\textwidth}{!}{%
\begin{tabular}{l|lcc|ccc}
\wefttop
\textbf{Method (Math-Trained)} & \textbf{Avg@4 $\uparrow$ ($\Delta$)} & \textbf{Maj@4 $\uparrow$} & \textbf{Pass@4 $\uparrow$} & \textbf{Physics $\uparrow$ (86)} & \textbf{Chemistry $\uparrow$ (93)} & \textbf{Biology $\uparrow$ (19)} \\
\hline
\multicolumn{7}{l}{\textit{\textbf{Qwen3-4B (Non-Think)}}} \\
\hline
Qwen3-4B Base & 44.32 & 46.97 & \textcolor{weftgreen}{\textbf{70.20}} & 54.36 & 32.80 & \textcolor{weftgreen}{\textbf{55.26}} \\
Offline Self-Think SFT & 44.70 {\scriptsize\color{weftgreen} (+0.38)} & 47.98 & \textcolor{weftgreen}{\textbf{70.20}} & 54.07 & 35.22 & 48.68 \\
OPSD~\citep{zhao2026opsd}$^\dagger$ & 45.20 {\scriptsize\color{weftgreen} (+0.88)} & 47.98 & 66.67 & 54.65 & \textcolor{weftgreen}{\textbf{36.56}} & 44.74 \\
TTRL~\citep{zuo2025ttrl} & 45.20 {\scriptsize\color{weftgreen} (+0.88)} & 45.45 & \textcolor{weftblue}{\textbf{68.69}} & \textcolor{weftblue}{\textbf{55.52}} & \textcolor{weftblue}{\textbf{35.75}} & 44.74 \\
$\text{OP}^2\text{SD}$~\citep{ichihara2026op2sd} & \textcolor{weftblue}{\textbf{45.45}} {\scriptsize\color{weftgreen} (+1.13)} & \textcolor{weftblue}{\textbf{48.48}} & \textcolor{weftred}{\textbf{71.21}} & 54.07 & 34.95 & \textcolor{weftred}{\textbf{57.89}} \\
\hline
GRPO-GT (Oracle)$^\dagger$ & \textcolor{weftred}{\textbf{47.22}} {\scriptsize\color{weftgreen} (+2.90)} & \textcolor{weftgreen}{\textbf{48.99}} & \textcolor{weftred}{\textbf{71.21}} & \textcolor{weftgreen}{\textbf{58.72}} & \textcolor{weftred}{\textbf{36.83}} & 46.05 \\
\hline
\textbf{\textsc{C2W} (Ours)} & \textcolor{weftgreen}{\textbf{46.34}} {\scriptsize\color{weftgreen} (+2.02)} & \textcolor{weftred}{\textbf{50.51}} & 67.17 & \textcolor{weftred}{\textbf{59.01}} & 33.06 & \textcolor{weftblue}{\textbf{53.95}} \\
\hline
\multicolumn{7}{l}{\textit{\textbf{Qwen3-8B (Non-Think)}}} \\
\hline
Qwen3-8B Base & 48.48 & 50.51 & 72.22 & 62.79 & \textcolor{weftblue}{\textbf{34.14}} & 53.95 \\
OPSD~\citep{zhao2026opsd}$^\dagger$ & 47.47 {\scriptsize\color{weftred} (-1.01)} & \textcolor{weftblue}{\textbf{54.55}} & 72.22 & 58.43 & \textcolor{weftred}{\textbf{35.22}} & 57.89 \\
Offline Self-Think SFT & 47.60 {\scriptsize\color{weftred} (-0.88)} & 54.04 & \textcolor{weftgreen}{\textbf{74.75}} & 61.34 & 33.60 & 53.95 \\
TTRL~\citep{zuo2025ttrl} & \textcolor{weftblue}{\textbf{49.49}} {\scriptsize\color{weftgreen} (+1.01)} & \textcolor{weftred}{\textbf{56.57}} & \textcolor{weftblue}{\textbf{74.24}} & \textcolor{weftblue}{\textbf{64.83}} & 32.26 & \textcolor{weftred}{\textbf{64.47}} \\
$\text{OP}^2\text{SD}$~\citep{ichihara2026op2sd} & \textcolor{weftgreen}{\textbf{50.00}} {\scriptsize\color{weftgreen} (+1.52)} & 51.01 & \textcolor{weftred}{\textbf{77.78}} & \textcolor{weftgreen}{\textbf{65.12}} & 33.33 & \textcolor{weftgreen}{\textbf{63.16}} \\
\hline
GRPO-GT (Oracle)$^\dagger$ & 47.85 {\scriptsize\color{weftred} (-0.63)} & 51.01 & \textcolor{weftblue}{\textbf{74.24}} & 59.30 & \textcolor{weftgreen}{\textbf{34.95}} & 59.21 \\
\hline
\textbf{\textsc{C2W} (Ours)} & \textcolor{weftred}{\textbf{50.51}} {\scriptsize\color{weftgreen} (+2.03)} & \textcolor{weftgreen}{\textbf{55.05}} & 73.23 & \textcolor{weftred}{\textbf{67.44}} & 32.80 & \textcolor{weftblue}{\textbf{60.53}} \\
\weftbot
\end{tabular}}
\end{table}
\FloatBarrier

\section{Verbatim Audit Prompts, Hygiene Gates, and Baseline Protocols}
\label{app:prompts}

\paragraph{Blind deliberative self-audit prompts.}
All audit calls apply the model's native chat template with \texttt{enable\_thinking=True} ($\text{temperature}{=}0.6, \text{top\_p}{=}0.95, \text{top\_k}{=}20$, max $6{,}144$ output tokens; candidate excerpts dynamically capped at $1{,}400{\to}950{\to}600{\to}350$ trailing characters to fit within a $10{,}240$-token context window).

\vspace{3pt}\noindent\textbf{1. Math Multi-Candidate Blind Audit ($M \ge 2$):}\par\vspace{1.5pt}
\noindent\fcolorbox{gray!50}{gray!6}{\parbox{0.97\linewidth}{\scriptsize\ttfamily\raggedright
Problem: \{problem\}\\[1.5pt]
Below are \{M\} candidate solutions in randomized order (at most one is correct, or all may have flaws).\\[1.5pt]
=== Candidate A === \{rep\_A\} \quad ... \quad === Candidate C === \{rep\_C\}\\[1.5pt]
Carefully audit each candidate step by step in your thinking to catch any arithmetic, algebraic, or logical error. If all candidates are flawed, solve the problem independently. Then, in your final response (after thinking), write a clear, self-contained, step-by-step solution without referring to `Candidate A/B/C', ending with the verified final answer inside \textbackslash boxed\{\}.
}}

\vspace{3pt}\noindent\textbf{2. Math Single-Candidate Adversarial Audit ($M = 1,\, |\mathcal{I}_1| < G$):}\par\vspace{1.5pt}
\noindent\fcolorbox{gray!50}{gray!6}{\parbox{0.97\linewidth}{\scriptsize\ttfamily\raggedright
Problem: \{problem\}\\[1.5pt]
Below is a candidate solution that may contain subtle arithmetic, algebraic, or logical errors.\\[1.5pt]
=== Candidate Solution === \{rep\}\\[1.5pt]
Carefully verify every step in your thinking from scratch to check for any hidden flaw. If it is wrong, derive the true solution independently. Then, in your final response (after thinking), write a clear, self-contained, step-by-step solution without referring to the candidate, ending with the verified final answer inside \textbackslash boxed\{\}.
}}

\vspace{3pt}\noindent\textbf{3. Zero-Unit-Test Code Mental-Execution Audit:}\par\vspace{1.5pt}
\noindent\fcolorbox{gray!50}{gray!6}{\parbox{0.97\linewidth}{\scriptsize\ttfamily\raggedright
You are given a Python programming task and candidate implementations in randomized order.\\[1.5pt]
Task Specification: \{spec\}\\[1.5pt]
=== Candidate A === \textasciigrave\textasciigrave\textasciigrave python \{code\_A\} \textasciigrave\textasciigrave\textasciigrave \quad ...\\[1.5pt]
Mentally trace tricky edge cases (empty inputs, zeros, negatives, duplicates, boundary sizes, off-by-one errors, return types) in your thinking to check whether each candidate is 100\% bug-free. In your final response (after thinking), first output a JSON object with keys "pass" and "fail" partitioning \{labels\}, e.g.\ \{"pass": ["A"], "fail": ["B", "C"]\}. Then, if no candidate (or only one) is completely bug-free, also provide a single clean, complete, self-contained Python solution inside a \textasciigrave\textasciigrave\textasciigrave python ... \textasciigrave\textasciigrave\textasciigrave\ block without referring to Candidate A/B/C.
}}

\paragraph{Clean-Solution Gate $\mathcal{G}(y^\star, a^\star)$ and baseline protocols.}
Before injecting $y^\star$ via Same-Weight Self-LUFFY, five deterministic checks must pass: (i) clean non-truncated termination with explicit \texttt{</think>}; (ii) $\ge 250$ chars ($\ge 40$ chars with \texttt{def}/\texttt{class} for code); (iii) zero leaked meta-audit strings (\texttt{candidate a/b/c}, \texttt{candidate solution}, \texttt{both/all/above candidates}, \texttt{<think>}, \texttt{</think>}); (iv) token length $\in [100, L_{\max}]$ ($[20, L_{\max}]$ for code); and (v) boxed answer matching $a^\star$ under \texttt{math\_verify}. For baselines: \textsc{OPSD}/$\text{OP}^2\text{SD}$ run the official \texttt{opsd\_trainer.py} (forward KL, \texttt{jsd\_token\_clip}$=0$, batch 16, $\text{lr}{=}2{\times}10^{-5}$); \textsc{TTRL}, \textsc{Intuitor}, \textsc{RENT}, and \texttt{GRPO-GT} share TRL \texttt{GRPOTrainer} + vLLM ($G{=}8$, max $4{,}096$ tokens, $\text{temperature}{=}1.1$, $\beta{=}0$, $\text{lr}{=}5{\times}10^{-6}$, \texttt{max\_grad\_norm}$=0.1$); Offline Self-Think SFT trains 100-step completion-only LoRA SFT on 2{,}000 clean stripped self-thinking solutions; and \texttt{GPQA-Diamond} evaluates all 198 questions (86 Physics, 93 Chemistry, 19 Biology; balanced options A:51, B:51, C:46, D:50) at $\texttt{val\_n}{=}4$ in Non-Think mode under the same evaluation harness.

\end{document}